\documentclass[10pt,twocolumn,letterpaper]{article}

\usepackage[pagenumbers]{cvpr} 

\definecolor{cvprblue}{rgb}{0.21,0.49,0.74}
\usepackage[pagebackref,breaklinks,colorlinks,allcolors=cvprblue]{hyperref}
\usepackage{booktabs}
\usepackage{graphicx}
\usepackage[table]{xcolor}
\usepackage{cuted}
\usepackage{capt-of}

\renewcommand{\paragraph}[1]{\vspace{0.5mm}\noindent\textbf{#1}}
\newcommand{\tablestyle}[2]{\setlength{\tabcolsep}{#1}\renewcommand{\arraystretch}{#2}\centering\small}
\newlength\savewidth

\definecolor{degray}{gray}{.6}

\makeatletter
\@ifundefined{checkmark}%
  {\providecommand{\ablyes}{\ensuremath{\surd}}}%
  {\providecommand{\ablyes}{\ensuremath{\checkmark}}}
\makeatother
\providecommand{\ablno}{\ensuremath{\times}}
\providecommand{\ablhead}[2]{\begin{tabular}[c]{@{}c@{}}#1\\#2\end{tabular}}
\providecommand{\tablestyle}[2]{\setlength{\tabcolsep}{#1}\renewcommand{\arraystretch}{#2}\centering\footnotesize}

\usepackage{tcolorbox}
\tcbuselibrary{listings, breakable}

\newtcblisting{promptbox}[1][]{
    colback=gray!10,
    colframe=black,
    fonttitle=\bfseries\small,
    top=2pt, bottom=2pt, left=2pt, right=2pt,
    boxsep=5pt,
    arc=3pt, outer arc=3pt,
    listing only,
    listing options={
        gobble=30,
        keepspaces=false,
        columns=fixed,
        basewidth=0.5em,
        basicstyle=\ttfamily,
        breaklines=true,          
        breakindent=0pt,          
        prebreak={},              
        postbreak={},             
    },
    #1
}

\def\confName{CVPR}
\def\confYear{2027}

\title{GoWAM: World Action Models with Subgoal Imagination}

\author{%
Jindi Lv$^{1,3}$\thanks{Equal contribution.}\quad
Junyi Bao$^{2,3}$\footnotemark[1]\quad
Chenxi Cheng$^{3}$\footnotemark[1]\quad
Peng Li$^{3}$\quad
Guangqiang Wang$^{3}$\\[2pt]
Yang Wang$^{3}$\quad
Yun Ye$^{3}$\quad
Xiaofeng Wang$^{3}$\quad
Yuhao Zhou$^{1}$\quad
Hongjie Wu$^{1}$\quad
Chunlin Zhou$^{2}$\\[2pt]
Jiancheng Lv$^{1}$\thanks{Corresponding authors.}\quad
Guan Huang$^{3}$\quad
Zheng Zhu$^{3}$\footnotemark[2]\\[6pt]
$^{1}$Sichuan University\qquad
$^{2}$Zhejiang University\qquad
$^{3}$GigaAI\\[4pt]
Project Page: \url{https://go-wam.github.io/}
}

\begin{document}
\maketitle
\setlength{\stripsep}{0pt}
\begin{strip}
    \vspace{-20pt}
    \centering
    \includegraphics[width=\textwidth]
    {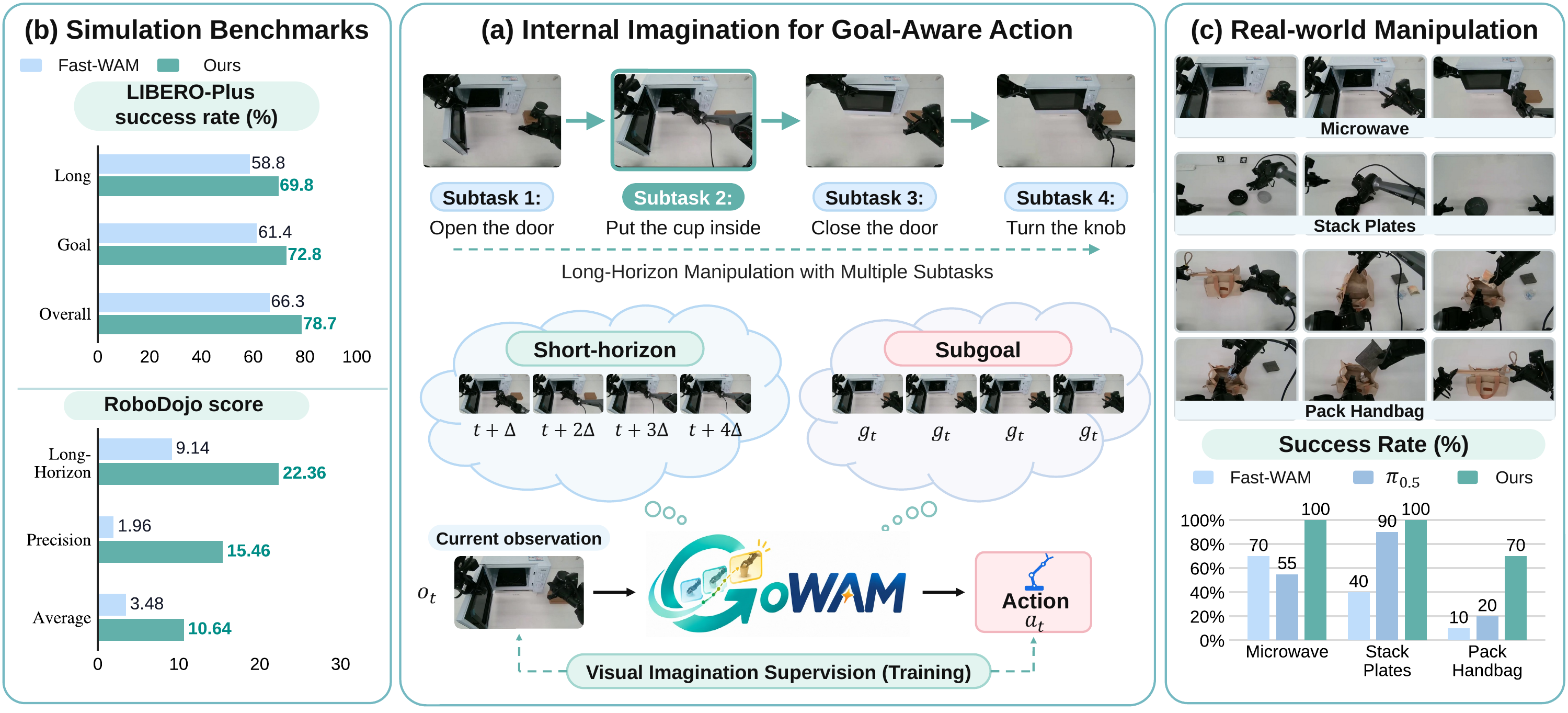}

    \captionof{figure}{
       \textbf{GoWAM: Subgoal Imagination for Goal-Aware Action Learning.}
(a) GoWAM jointly predicts short-horizon future frames
and subtask completion states, providing complementary
visual supervision for goal-aware action learning.
(b) GoWAM consistently outperforms Fast-WAM
on LIBERO-Plus and RoboDojo.
(c) GoWAM outperforms both baselines across
three real-world tasks, achieving 70\% success
on the challenging 20-subtask Pack Handbag task.
}
\label{fig:teaser}
\vspace{30pt}
\end{strip}
\begin{abstract}
World Action Models (WAMs) jointly predict
future visual dynamics and robot actions,
offering a promising paradigm for robotic
manipulation. However, predicting how the
environment evolves does not necessarily
indicate what state the robot should reach
to complete its current subtask, limiting
progress awareness in long-horizon tasks.
We propose GoWAM, a goal-aware World Action
Model that introduces subgoal imagination
to guide long-horizon action learning.
By jointly predicting short-horizon future
frames and subtask completion states,
GoWAM complements local dynamics prediction
with goal-directed visual supervision.
We further incorporate subtask-structured
historical memory to capture task progress
and joint video--action self-distillation
to transfer memory-conditioned knowledge
to a memory-free student, enabling efficient
action prediction without historical memory
or video rollout at inference.
Experiments on LIBERO-Plus and RoboDojo
demonstrate competitive performance without
prior robot-data pretraining, including
an average score of 10.64 on RoboDojo.
Across three real-world manipulation tasks,
GoWAM achieves 90\% overall success.
Notably, on a challenging 20-subtask
handbag-packing task involving deformable
objects, GoWAM outperforms the
robot-data-pretrained $\pi_{0.5}$ by
50 percentage points in success rate.
\end{abstract}
\section{Introduction}
\label{sec:intro}

Enabling robots to perform diverse and complex tasks in real-world environments remains a fundamental goal of embodied intelligence. Recent advances in World Action Models (WAMs) have introduced a promising paradigm that jointly models future visual dynamics and robot actions~\cite{ye2026world,kim2026cosmos,yuan2026fast,ni2026gigaworld,lv2026viva,bi2026motus,wang2026openwam,cai2026aha,team2026gigabrain05,team2026gigabrain07}. By predicting how the environment evolves in response to robot actions, WAMs provide rich visual supervision that facilitates the learning of action representations grounded in physical interactions. This predictive learning paradigm has demonstrated promising generalization capabilities across diverse manipulation tasks, highlighting the potential of world modeling for robotic control~\cite{ye2026world,zhou2026zero}.

Despite these advances, long-horizon robotic manipulation remains challenging for WAMs. Unlike isolated interactions, complex tasks involve multiple interdependent stages, where locally plausible actions do not necessarily lead to meaningful task progress. While short-horizon visual prediction captures how interactions unfold, it alone provides limited guidance on whether the robot is progressing toward completing the current task stage. This limitation becomes increasingly consequential as small deviations accumulate over extended sequences of actions.

To address these challenges, recent studies have explored longer-horizon visual prediction~\cite{cai2026aha,huang2026long,shang2025longscape} and explicit planning for robotic manipulation~\cite{hatch2025ghil,ni2024generate,zhang2026world}. While longer-range prediction captures more distant visual dynamics, it does not necessarily distinguish which changes matter for task progress. Explicit planning provides structured guidance but may introduce additional inference-time overhead. These limitations motivate rethinking how future visual prediction can better support long-horizon action learning in WAMs.

We hypothesize that \textit{robots can benefit from an awareness of the desired outcome of their current subtask.} While WAMs can predict the visual consequences of robot actions, such predictions may not reveal what state the robot needs to reach before proceeding to the next stage. For instance, predicting how a drawer moves does not tell the robot how far it must open before an object becomes reachable. Such subgoal-level foresight provides a concrete reference for task progress, complementing short-horizon visual prediction to support long-horizon action learning.

In this paper, we propose \textbf{GoWAM} (\textbf{Go}al-aware \textbf{W}orld \textbf{A}ction \textbf{M}odel), a framework that enhances long-horizon manipulation through subgoal imagination. During training, GoWAM jointly predicts short-horizon future frames and the desired completion state of the current subtask, providing complementary supervision for local dynamics and subgoal-aware action learning. To further enhance subgoal-level progress awareness, we introduce subtask-structured historical memory built from previously completed subtasks and employ joint video--action self-distillation to transfer its benefits to memory-free predictions. At inference, GoWAM directly predicts actions without requiring subgoal generation or historical memory.


We evaluate GoWAM on LIBERO-Plus and RoboDojo, achieving competitive performance without robot-data pretraining, including a 10.64 average score and 7.25\% success rate on RoboDojo. Across three real-world tasks, GoWAM achieves 90\% overall success. Notably, on the challenging Pack Handbag task involving 20 sequential subtasks and deformable object manipulation, GoWAM outperforms the robot-data-pretrained $\pi_{0.5}$ by 50 percentage points in success rate. These results highlight its effectiveness in complex, long-horizon manipulation.

We highlight the main contributions of this paper below:

\begin{itemize}
    \item We introduce subgoal imagination for WAMs, complementing short-horizon visual prediction with subtask completion states to promote goal-aware action learning.

    \item We develop subtask-structured historical memory to enhance subgoal-level progress awareness, together with joint video--action self-distillation to transfer its benefits to memory-free action prediction.

    \item GoWAM achieves competitive results
on LIBERO-Plus and RoboDojo without
robot-data pretraining.
In real-world tasks, it achieves 100\%
success on two tasks and 70\% on the
challenging 20-subtask Pack Handbag task.
\end{itemize}

\section{Related Work}
\label{sec:formatting}

\subsection{World Action Models}

World Action Models (WAMs) jointly model future visual dynamics
and robot actions, leveraging predictive supervision to improve
robotic manipulation and generalization~\cite{zhu2025unified,cen2025worldvla,ye2026world,kim2026cosmos}. Recent studies
extend this paradigm through scalable video--action pretraining
and flexible architectures~\cite{bi2026motus,zhang2026native,yu2026openwam,guo2026video}, richer motion and geometric
supervision~\cite{yuan2026dreamwam,yang20264d}, and in-context task generalization~\cite{zhou2026zero}.

Meanwhile, Fast-WAM demonstrates that video co-training can
benefit action learning without test-time video generation~\cite{yuan2026fast},
while other works explore efficient methods for incorporating future information~\cite{zhao2026faster,wang2026glancewam}.
To support long-horizon manipulation, recent approaches further explore long-range temporal modeling, semantic task-state representations, and event-structured memory~\cite{cai2026aha,huang2026long,yang2026world}.

Despite these advances, short-horizon visual prediction
primarily captures local interaction dynamics, without
explicitly specifying the desired completion state of the
current subtask. In contrast, GoWAM complements short-horizon
prediction with subtask completion-state supervision during
training, promoting goal-aware action learning without
explicit subgoal generation at inference.

\begin{figure*}[t!]
    \centering
    \includegraphics[width=\textwidth]{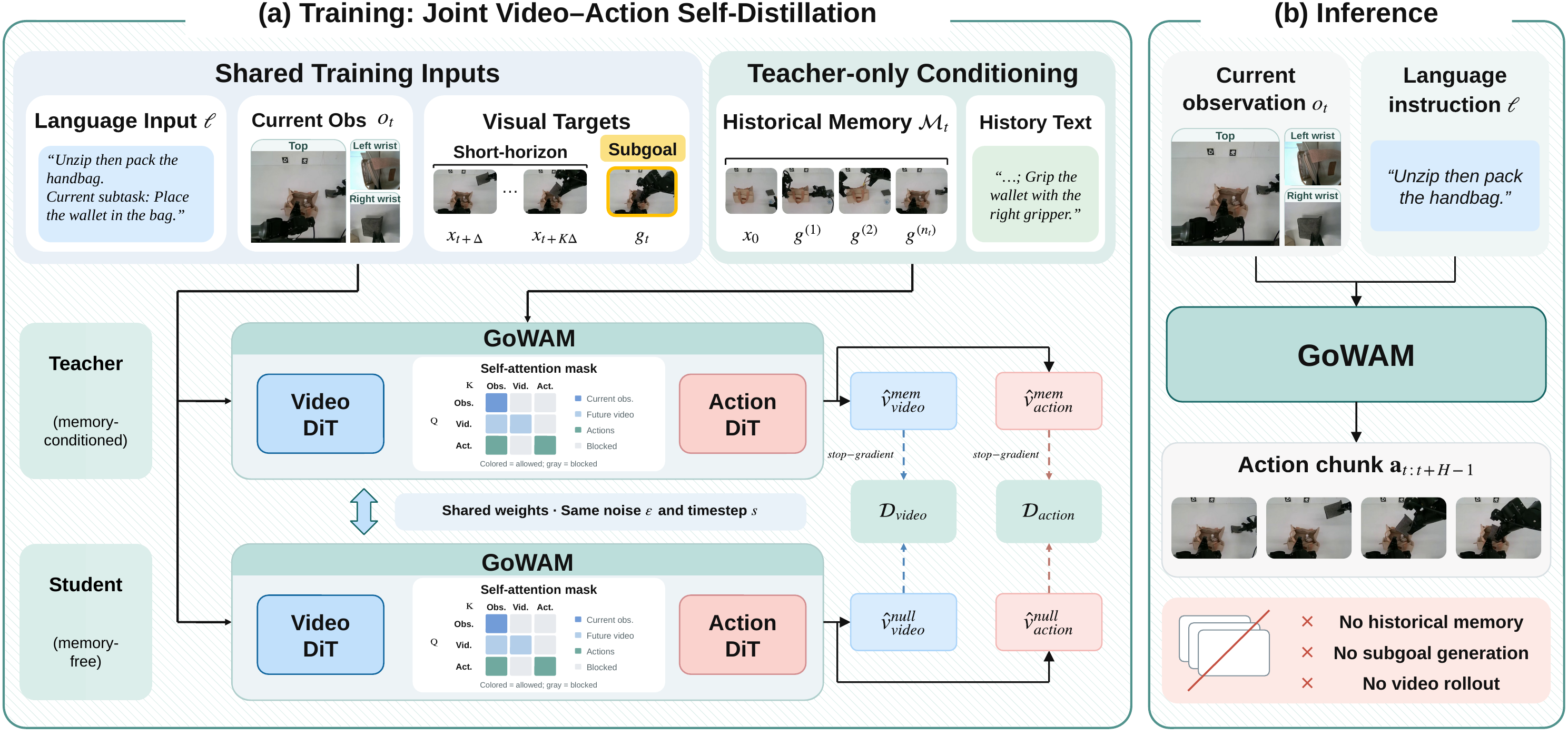}
    \caption{
        \textbf{Overview of GoWAM.}
        (a) Training combines subgoal-guided visual supervision,
        subtask-structured historical memory, and joint video--action
        self-distillation with shared weights.
        Memory-conditioned predictions serve as stop-gradient targets
        for the memory-free pathway.
        (b) At inference, GoWAM predicts action chunks from the current
        observation and task instruction, without historical memory
        or future video rollout.
    }
    \label{fig:overview}
\end{figure*}
\subsection{Subgoal-Guided Manipulation}

Recent studies have explored visual subgoals to support
long-horizon robotic manipulation. Prior approaches generate
intermediate goal images or video plans to guide
goal-conditioned policies~\cite{du2023learning,black2024zero,ni2024generate,hatch2025ghil}. Generalist VLA policies
such as $\pi_{0.7}$~\cite{intelligence2026pi} further leverage visual subgoals as
conditioning signals for action prediction~\cite{intelligence2026pi}. These
approaches typically inject task structure through explicit
visual targets or external planning procedures.

More recently, WAM-based approaches have integrated visual
subgoals with action learning. ProWAM predicts progress-indexed
visual subgoals alongside robot actions~\cite{zhang2026world}, while other
methods incorporate semantic subtask reasoning or latent
visual goals into world-action modeling~\cite{yang2026world,chen2026lawam}. However,
visual subgoals defined by temporal horizons or trajectory
progress may not align with the completion state required
to advance to the next task stage.

In contrast, GoWAM emphasizes the complementary roles of
short-horizon visual prediction and subtask completion-state
supervision. By jointly learning how local interactions unfold
and what the current task stage should accomplish, GoWAM
strengthens goal-aware action learning. Subtask-structured
historical memory further provides task progress context
during training, with its benefits transferred to memory-free
action prediction through joint video--action self-distillation.

\section{Method}
\subsection{Overview of GoWAM}
\label{sec:overview}

We propose GoWAM, a goal-aware world action model
designed to enhance long-horizon manipulation through
subgoal imagination. Given the current observation
$o_t$ and language instruction $\ell$, GoWAM learns
to predict an action chunk $\mathbf{a}_{t:t+H-1}$
through joint modeling of robot actions, short-horizon
visual dynamics, and the desired completion state
$g_t$ of the current subtask during training.
By connecting local interaction dynamics with
subtask-level objectives, GoWAM promotes goal-aware
action learning.

As illustrated in Fig.~\ref{fig:overview}, GoWAM
comprises three key components. First, subgoal-guided
visual supervision trains the model to jointly predict
short-horizon future frames and the subtask completion
state, providing complementary supervision for local
execution and goal-oriented action learning. Second,
subtask-structured historical memory $\mathcal{M}_t$
incorporates visual context from previously completed
subtasks to provide explicit task-progress guidance
during training. Finally, joint video--action
self-distillation transfers the guidance of
memory-conditioned predictions to a memory-free
pathway. At inference, GoWAM directly predicts
action chunks from $o_t$ and $\ell$, without requiring
historical memory, auxiliary subtask text, or explicit
future frame and subgoal generation.

\subsection{Subgoal-Guided Visual Supervision}
\label{sec:supervision}

Short-horizon visual prediction captures local interaction
dynamics but provides limited guidance on the desired
completion state of the current subtask. To address this,
GoWAM jointly predicts short-horizon future frames and
the subtask completion state using a shared video expert.

Given a training trajectory, we sample $K$ future frames
$\{x_{t+i\Delta}\}_{i=1}^{K}$ at interval $\Delta$ and
define the visual subgoal as $g_t=x_{\tau_t}$, where
$\tau_t$ denotes the completion time of the current
subtask. We arrange these targets in temporal order:
\begin{equation}
    \mathcal{S}_t =
    \operatorname{Sort}_{\mathrm{time}}
    \left(
        [(x_{t+i\Delta},t+i\Delta)]_{i=1}^{K}
        \mathbin{\Vert} [(g_t,\tau_t)]
    \right).
    \label{eq:ordered_visual_targets}
\end{equation}
where $\Vert$ denotes sequence concatenation.
Unlike fixed-horizon prediction, the temporal distance
of the visual subgoal is determined by the subtask
completion event rather than a predefined offset.
Temporal sorting preserves the chronological relationships
between short-horizon dynamics and subtask completion.

To accommodate the temporal compression factor $r$
of the video VAE, we pad the ordered sequence by
repeating the temporally latest target frame when
needed, preserving its original type label.
The resulting frames are encoded into visual latents
$Z_1=\{z_{1,j}\}_{j=1}^{J}$.
For flow matching, we sample Gaussian noise
$\epsilon\sim\mathcal{N}(0,I)$ and timestep
$s\sim\mathcal{U}(0,1)$, and define
\begin{equation}
    Z_s=(1-s)\epsilon+sZ_1,
    \qquad
    U_s=Z_1-\epsilon.
    \label{eq:visual_flow}
\end{equation}

Since temporal compression may combine short-horizon
and subgoal frames within a single latent, we introduce
two learnable type embeddings, $e_{\mathrm{short}}$
and $e_{\mathrm{subgoal}}$. Let $\alpha_j$ denote
the fraction of subgoal-labeled frames in the $j$-th
temporal group. We construct the type-aware token as
\begin{equation}
    \tilde{z}_{s,j}
    =
    z_{s,j}
    +(1-\alpha_j)e_{\mathrm{short}}
    +\alpha_j e_{\mathrm{subgoal}},
    \qquad j=1,\ldots,J.
    \label{eq:type_aware_latent}
\end{equation}
This distinguishes short-horizon and subgoal
supervision even within mixed temporal groups.

With $\tilde{Z}_s=\{\tilde{z}_{s,j}\}_{j=1}^{J}$,
the visual flow-matching loss under the base
conditioning is
\begin{equation}
    \mathcal{L}_{\mathrm{vis}}
    =
    \mathbb{E}_{s,\epsilon}
    \left[
    \frac{
        \sum_{j=1}^{J}m_j
        \left\|
        v_\theta(\tilde{Z}_s,s\mid o_t,\ell)_j
        -U_{s,j}
        \right\|_2^2
    }{
        \sum_{j=1}^{J}m_j}
    \right],
    \label{eq:visual_loss}
\end{equation}
where $m_j\in\{0,1\}$ masks invalid visual latents
beyond the episode boundary.

To prevent action prediction from accessing future
visual targets, action tokens are allowed to attend
to current observation tokens but are blocked from
attending to future video tokens.
This allows subgoal-guided visual prediction to serve
as an auxiliary training objective without introducing
a dependency on video generation at inference.

\subsection{Subtask-Structured Historical Memory}
\label{sec:memory}

In long-horizon manipulation, the current observation
may not fully reveal which subtasks have been completed,
making it difficult to determine the desired completion
state of the current subtask.
To provide explicit task-progress context during training,
we introduce a subtask-structured historical memory
$\mathcal{M}_t$ that preserves visual evidence of
completed subtasks.

At timestep $t$, we construct $\mathcal{M}_t$ from
the initial frame $x_0$ and the completion frames of
up to $N$ previously completed subtasks, padding unused
slots with zero images:
\begin{equation}
    \mathcal{M}_t =
    [x_0, g^{(1)}, \ldots, g^{(n_t)},
    x_{\varnothing}, \ldots, x_{\varnothing}],
    \label{eq:historical_memory}
\end{equation}
where $n_t \leq N$ is the number of retained completed
subtasks before $t$, $g^{(i)}$ denotes the completion
frame of the $i$-th retained subtask, and
$x_{\varnothing}$ denotes a zero image.
The initial frame is always retained, while the remaining
slots preserve the most recent $N$ subtask completion
frames in chronological order following a first-in-first-out
(FIFO) strategy.

We encode $\mathcal{M}_t$ using a frozen video VAE
with temporal compression and patchify the resulting
latents. To leverage the pretrained conditioning
interface, we employ a shared memory MLP to project
the visual patches into the same feature dimension
as the pretrained text embeddings:
\begin{equation}
    H_t =
    \operatorname{MLP}_{\mathrm{mem}}
    \left(
        \operatorname{Patchify}
        \left(
            \operatorname{VAE}(\mathcal{M}_t)
        \right)
    \right)
    + e_{\mathrm{mem}},
    \label{eq:memory_tokens}
\end{equation}
where $e_{\mathrm{mem}}$ is a learnable memory type
embedding initialized to zero.
The resulting memory tokens are subsequently mapped
into the conditioning space of each expert through
its pretrained text embedding layer:
\begin{equation}
    H_t^{(b)} =
    \operatorname{TextEmbed}^{(b)}(H_t),
    \quad b \in \{\mathrm{vid}, \mathrm{act}\},
    \label{eq:memory_projection}
\end{equation}
where $b$ indexes the video and action experts.
This design enables both experts to share a common
memory representation while reusing their respective
pretrained conditioning projections.

The projected memory tokens are injected into each
DiT block through an additional cross-attention branch
parallel to the pretrained text cross-attention.
Within each expert, the two branches share the query
projection but use separate key and value projections:
\begin{equation}
\begin{aligned}
\hat{X}^{(l)} = X^{(l)}
&+ \operatorname{Attn}
(Q^{(l)}, K_{\mathrm{txt}}^{(l)}, V_{\mathrm{txt}}^{(l)}) \\
&+ \operatorname{Attn}
(Q^{(l)}, K_{\mathrm{mem}}^{(l)}, V_{\mathrm{mem}}^{(l)}).
\end{aligned}
\label{eq:memory_attention}
\end{equation}
We initialize the memory key projection from the
pretrained text key projection and zero-initialize
the memory value projection, ensuring that the memory
branch initially contributes zero and preserves the
original attention output at initialization.
The memory cross-attention branch is disabled in the
memory-free pathway, leaving the original text
cross-attention unchanged.

\subsection{Joint Video--Action Self-Distillation}
\label{sec:distillation}

While subtask-structured historical memory $\mathcal{M}_t$
provides explicit task-progress guidance during training,
its construction relies on identified subtask completion
frames. To retain the benefits of memory-conditioned
training without relying on historical context at
inference, we introduce joint video--action
self-distillation, which transfers memory-conditioned
predictions to a memory-free pathway.

\begin{table*}[t]
    \caption{
Zero-shot evaluation on LIBERO-Plus.
Success rates (\%) are reported across seven
perturbation dimensions.
Methods are grouped by prior embodied robot-data
pre-training.
Without prior robot-data pre-training, GoWAM achieves
the highest overall success rate.
    }
    \label{tab:liberoplus}
    \tablestyle{11.5pt}{1.0}
    \begin{tabular}{l|cccccccc}
        \toprule
        Method
        & Camera
        & Robot
        & Language
        & Light
        & Background
        & Noise
        & Layout
        & Total \\
        \midrule

        \multicolumn{9}{l}{
            \textit{w/ Prior Embodied Robot-Data Pre-training}
        } \\
        \midrule

        UniVLA~\cite{bu2025univla}
        & 1.8 & 46.2 & 69.6 & 69.0
        & 81.0 & 21.2 & 31.9 & 42.9 \\

        $\pi_{0}$~\cite{black2024pi0}
        & 13.8 & 6.0 & 58.8 & 85.0
        & 81.4 & 79.0 & 68.9 & 53.6 \\



        RIPT-VLA~\cite{tan2025interactive}
        & 55.2 & 31.2 & 77.6 & 88.4
        & 91.6 & 73.5 & 74.2 & 68.4 \\

        OpenVLA-OFT~\cite{kim2025fine}
        & 56.4 & 31.9 & 79.5 & 88.7
        & 93.3 & 75.8 & 74.2 & 69.6 \\

        X-VLA~\cite{zheng2026x}
        & 23.4 & \textbf{89.7} & 75.7 & 88.2
        & \textbf{96.0} & 62.7 & 71.8 & 71.4 \\

        VLA-JEPA~\cite{sun2026vla}
        & 64.2 & 67.7 & \textbf{88.1} & 91.8
        & 93.4 & 65.8 & 83.9 & 77.9 \\

        GE-Act~\cite{liao2026genie}
        & 60.7 & 77.0 & 77.4 & 95.8
        & 86.0 & 90.9 & 80.2 & 80.3 \\

        GAM~\cite{han2026geometric}
        & \textbf{83.1} & 70.0 & 84.8 & \textbf{97.2}
        & 94.3 & \textbf{95.3} & 79.1 & 85.5 \\

        $\pi_{0.5}$~\cite{intelligence2025pi_}
        & 75.4 & 77.5 & 85.6 & 96.9
        & 94.6 & 89.7 & \textbf{85.7} & \textbf{85.7} \\

        \midrule
        \multicolumn{9}{l}{
            \textit{w/o Prior Embodied Robot-Data Pre-training}
        } \\
        \midrule

        Fast-WAM~\cite{yuan2026fast}
        & 16.4 & 44.5 & 68.9 & 78.2
        & 53.7 & 37.7 & 60.7 & 51.5 \\


        4D-WAM~\cite{yang20264d}
        & 45.2 & 64.3 & 90.6 & 94.3
        & 57.7 & 69.1 & 79.2 & 71.0 \\

        ST-WAM~\cite{wang2026st}
        & 55.4 & 60.1 & 79.3 & 93.0
        & 74.2 & 79.5 & 74.3 & 72.8 \\

        SG-WAM~\cite{zhao2026sg}
        & \textbf{58.6} & 48.9 & 81.4 & 89.8
        & \textbf{86.1} & 80.7 & 74.2 & 73.0 \\

        \rowcolor[RGB]{230,242,250}
        \textbf{GoWAM}
        & 56.2
        & \textbf{76.8}
        & \textbf{93.2}
        & 95.2
        & 68.4
        & \textbf{81.0}
        & \textbf{82.2}
        & \textbf{78.7} \\

        \bottomrule
    \end{tabular}
\end{table*}

\begin{table*}[t]
    \centering
    \caption{
    Multi-task evaluation on RoboDojo.
Each cell reports Score / Success Rate (\%).
Methods are grouped by prior embodied robot-data
pre-training, with bold indicating the best
result for each metric within each group.
GoWAM achieves the best overall performance
among methods without prior robot-data pre-training,
with particularly strong results on long-horizon
and precision-intensive tasks.
    }
    \label{tab:robodojo_multitask}
    \renewcommand{\arraystretch}{1.05}
    \setlength{\tabcolsep}{6pt}
    \tablestyle{7.5pt}{1.1}
    \begin{tabular}{l|cccccc}
        \toprule
        Method
        & Generalization
        & Precision
        & Long-Horizon
        & Memory
        & Open
        & Average \\
        \midrule

        \multicolumn{7}{l}{
            \textit{w/ Prior Embodied Robot-Data Pre-training}
        } \\
        \midrule

        X-VLA~\cite{zheng2026x}
        & 10.47 / 6.78
        & 18.32 / 12.00
        & 16.53 / 9.75
        & 4.76 / 3.56
        & 0.55 / 0.50
        & 10.13 / 6.52 \\

        InternVLA-A1.5~\cite{ma2026internvla}
        & 10.35 / 6.83
        & 15.23 / 10.17
        & 23.80 / 13.75
        & 4.93 / 3.56
        & 1.43 / 1.42
        & 11.15 / 7.14 \\

        $\pi_{0.5}$~\cite{intelligence2025pi_}
        & 13.38 / 8.17
        & 12.40 / 5.50
        & 23.54 / 14.67
        & 5.89 / 4.67
        & 1.98 / 1.67
        & 11.44 / 6.93 \\

        Spatial Forcing~\cite{li2026spatial}
        & 14.12 / 9.34
        & 17.32 / 10.58
        & 23.26 / 14.58
        & 5.43 / 4.11
        & 1.78 / 1.58
        & 12.38 / 8.04 \\

        Hy-Embodied-0.5-VLA~\cite{zhang2026hy}
        & 11.78 / 8.39
        & 13.81 / 8.00
        & 25.74 / 14.92
        & 13.37 / 12.11
        & 0.65 / 0.58
        & 13.07 / 8.80 \\

        Xiaomi-Robotics-1~\cite{team2026xiaomi}
        & \textbf{23.54 / 17.00}
        & 26.69 / 18.83
        & 38.39 / 23.67
        & 7.81 / 6.56
        & \textbf{3.94 / 3.58}
        & 20.07 / 13.93 \\

        GalaxeaVLA (G0.5)~\cite{liu2026g0}
        & 18.46 / 12.83
        & \textbf{28.25 / 20.42}
        & \textbf{44.12 / 32.25}
        & 8.61 / 7.33
        & 1.73 / 1.58
        & 20.23 / 14.88 \\

        DM0.5~\cite{dexmal2026opendm}
        & 15.77 / 10.95
        & 24.82 / 16.75
        & 33.70 / 19.50
        & \textbf{47.74 / 47.44}
        & 2.43 / 2.08
        & \textbf{24.90 / 19.34} \\

        \midrule
        \multicolumn{7}{l}{
            \textit{w/o Prior Embodied Robot-Data Pre-training}
        } \\
        \midrule

        Fast-WAM~\cite{yuan2026fast}
        & 2.33 / 1.11
        & 1.96 / 0.00
        & 9.14 / 5.17
        & 3.55 / 3.44
        & 0.42 / 0.42
        & 3.48 / 2.03 \\

        AHA-WAM~\cite{cai2026aha}
        & 5.79 / 3.27
        & 5.86 / 2.42
        & 8.61 / 2.67
        & 2.97 / 2.78
        & \textbf{0.88 / 0.83}
        & 4.82 / 2.39 \\

        StarVLA-$\alpha$~\cite{ye2026starvla}
        & 3.94 / 2.33
        & 9.90 / 4.33
        & 14.15 / 6.50
        & 3.34 / 2.44
        & 0.67 / 0.58
        & 6.40 / 3.24 \\

        X-WAM~\cite{zheng2026x}
        & 7.39 / 3.33
        & 6.72 / 1.83
        & 17.47 / 9.08
        & \textbf{6.32} / 4.67
        & 0.57 / 0.25
        & 7.69 / 3.83 \\

        \rowcolor[RGB]{230,242,250}
        \textbf{GoWAM}
        & \textbf{9.43 / 6.00}
        & \textbf{15.46 / 11.00}
        & \textbf{22.36 / 13.75}
        & 5.37 / \textbf{5.00}
        & 0.60 / 0.50
        & \textbf{10.64 / 7.25} \\

        \bottomrule
    \end{tabular}
\end{table*}

For each training sample, we perform two forward passes
through the same model with shared parameters.
Both passes receive the current observation $o_t$,
the task instruction $\ell$, and the current subtask text.
The memory-conditioned pass additionally receives
the historical visual memory $\mathcal{M}_t$ and
textual descriptions of previously completed subtasks,
whereas the memory-free pass excludes both forms of
historical context. To reduce reliance on auxiliary
textual conditions, we independently apply dropout
to the current subtask text and historical text
during training.

Both passes use identical noise and flow timesteps
for video and action prediction and are supervised
by the corresponding ground-truth velocities, with
flow-matching losses $\mathcal{L}_{\mathrm{FM}}^c =
\mathcal{L}_{\mathrm{vis}}^c +
\mathcal{L}_{\mathrm{act}}^c$ for
$c \in \{\mathrm{mem},\mathrm{null}\}$.

To transfer task-progress guidance from the
memory-conditioned pathway, we additionally align
the video and action velocity predictions of the
memory-free pass with those of the memory-conditioned
pass, treating the latter as stop-gradient targets.
The overall objective is
\begin{equation}
\begin{aligned}
\mathcal{L}
={}& \mathcal{L}_{\mathrm{FM}}^{\mathrm{mem}}
+\mathcal{L}_{\mathrm{FM}}^{\mathrm{null}} \\
&+\lambda\left(
\mathcal{D}_{\mathrm{video}}
+\mathcal{D}_{\mathrm{action}}
\right),
\end{aligned}
\label{eq:distillation_loss}
\end{equation}
where $\lambda$ controls the distillation strength,
and the consistency losses are
\begin{equation}
\begin{aligned}
\mathcal{D}_{\mathrm{video}}
&=
\frac{
\sum_{j=1}^{J}m_j
\left\|
\hat{v}_{\mathrm{video},j}^{\mathrm{null}}
-\operatorname{sg}
\left(\hat{v}_{\mathrm{video},j}^{\mathrm{mem}}\right)
\right\|_2^2
}{
\sum_{j=1}^{J}m_j
},\\
\mathcal{D}_{\mathrm{action}}
&=
\left\|
\hat{v}_{\mathrm{action}}^{\mathrm{null}}
-\operatorname{sg}
\left(\hat{v}_{\mathrm{action}}^{\mathrm{mem}}\right)
\right\|_2^2,
\end{aligned}
\label{eq:consistency_losses}
\end{equation}
where $\hat{v}_{\mathrm{video}}^c$ and
$\hat{v}_{\mathrm{action}}^c$ denote the predicted
velocities under conditioning $c$,
$m_j \in \{0,1\}$ masks invalid visual latents,
and $\operatorname{sg}(\cdot)$ denotes stop-gradient.

By jointly distilling video and action predictions,
GoWAM encourages the memory-free pathway to benefit
from task-progress guidance without explicitly accessing
historical context. At inference, GoWAM predicts action
chunks directly from $o_t$ and $\ell$, without historical
memory, auxiliary subtask text, or explicit future
frame and subgoal generation.

\section{Experiments}

\begin{figure*}[t]
    \centering
    \begin{subfigure}[t]{0.41\textwidth}
        \centering
        \includegraphics[width=\linewidth]
        {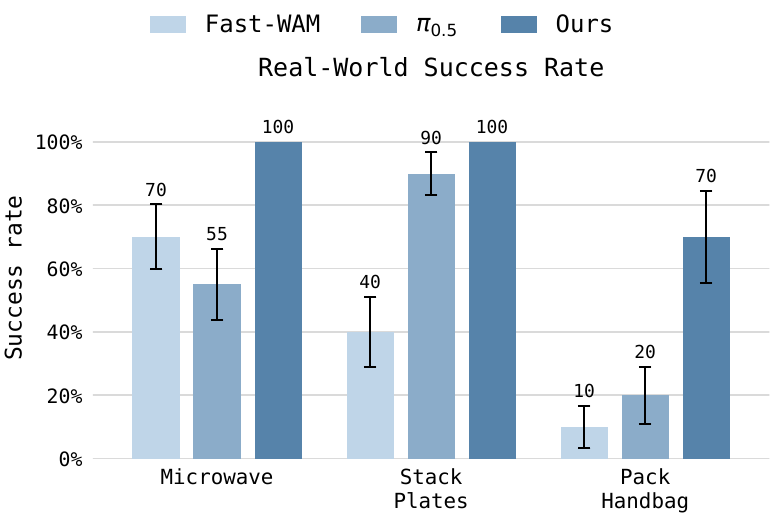}
        \caption{Success rate.}
        \label{fig:real_success_rate}
    \end{subfigure}
    \hspace{25pt}
    \begin{subfigure}[t]{0.41\textwidth}
        \centering
        \includegraphics[width=\linewidth]
        {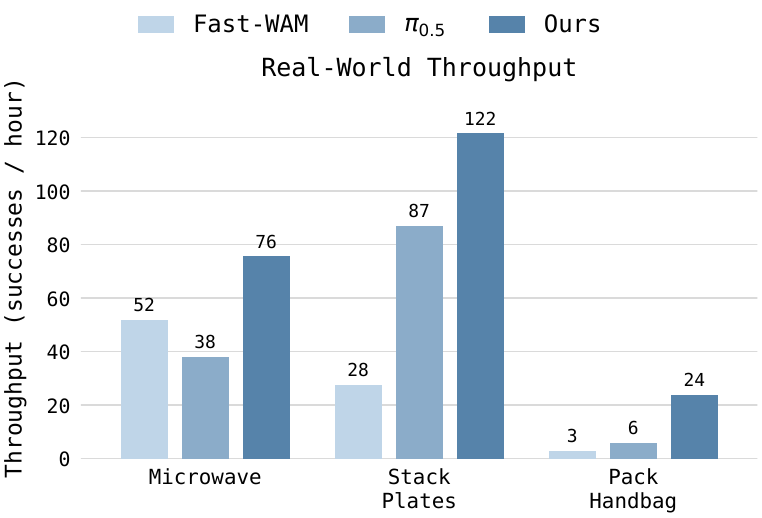}
        \caption{Throughput.}
        \label{fig:real_throughput}
    \end{subfigure}
    \caption{
        Real-world evaluation on three manipulation tasks.
(a) Task success rates (\%).
(b) Throughput (successful completions per hour).
GoWAM outperforms Fast-WAM and $\pi_{0.5}$
across all three tasks in both metrics,
with particularly strong gains on Pack Handbag,
demonstrating improved manipulation reliability
and execution efficiency.
    }
    \label{fig:real_world_performance}
\end{figure*}

\begin{figure*}[t]
    \centering
    \includegraphics[width=\textwidth]
    {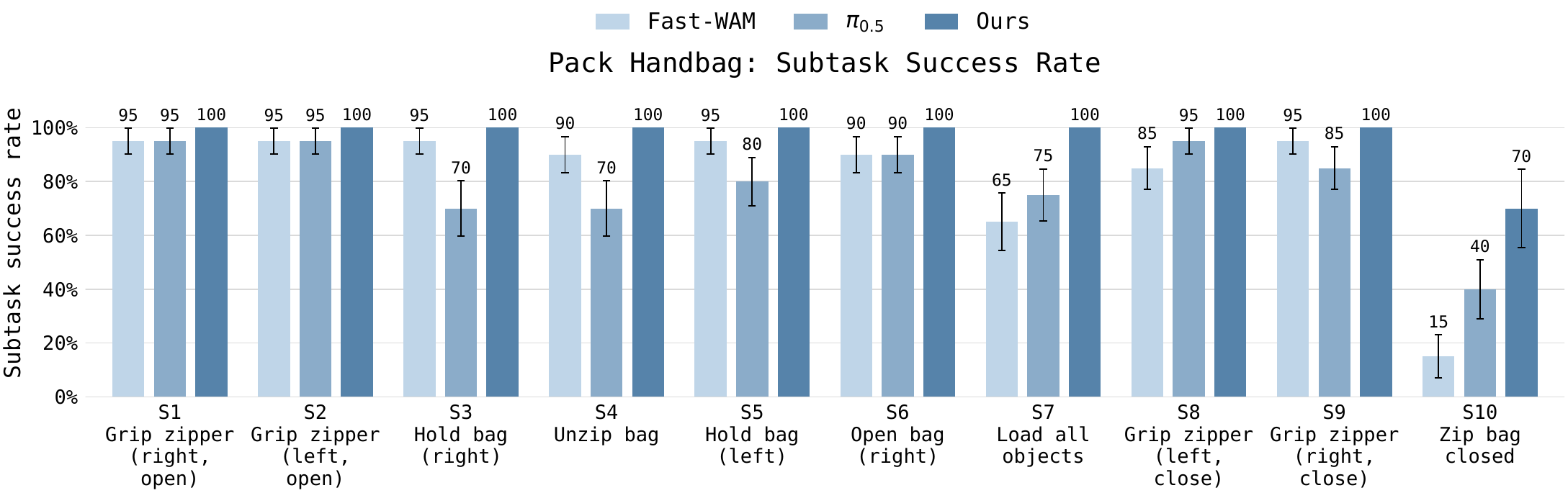}
    \caption{
Subtask success rates on the real-world
Pack Handbag task.
The ten evaluation stages form a
coarse-grained decomposition and do not
correspond one-to-one with the 20 visual
subgoals used for training.
GoWAM achieves 100\% success across the
first nine stages and outperforms both
baselines on the final zipper-closing stage,
showing reliable multi-stage execution
and fine-grained manipulation.
    }
    \label{fig:handbag_subtask_comparison}
\end{figure*}

\subsection{Experimental Setup}
\label{sec:experiments_setup}

\paragraph{Simulation Benchmarks.}
We evaluate GoWAM on LIBERO-Plus~\cite{fei2025libero} and RoboDojo~\cite{chen2026robodojo},
which assess complementary aspects of robotic
manipulation. LIBERO-Plus evaluates robustness
to variations in initial states and environments,
with 1--6 subgoals per task, whereas RoboDojo
focuses on long-horizon compositional tasks
involving 1--15 subgoals.

\paragraph{Real-World Tasks.}
We further evaluate GoWAM on a real-world robotic
platform equipped with PiperX robotic arms.
We adopt three manipulation tasks to evaluate
different aspects of real-world robotic performance:
\begin{itemize}
    \item \textit{Microwave (4 subtasks)}.
    The robot opens the microwave door, places a
    cup inside, closes the door, and turns the
    timer knob. This task evaluates the ability
    to coordinate multiple manipulation stages
    involving distinct interaction types.
    \item \textit{Stack Plates (2 subtasks).}
    The robot sequentially stacks three dishes
    from different initial positions. This task
    is designed to evaluate position generalization,
    testing whether the model can reliably
    execute the task under varying object
    configurations.
    \item \textit{Pack Handbag (20 subtasks).}
    The robot unzips a handbag, opens it, packs multiple items, and closes the zipper. This challenging task integrates long-horizon execution, deformable-object manipulation, and precise control, evaluating GoWAM's ability to perform complex manipulation in real-world environments.
\end{itemize}
Visualizations of the detailed subtask sequences
for all three tasks are provided in the Appendix.
We evaluate all methods under standard,
position-generalization, and
environmental-generalization conditions,
reporting task success rates over 20 trials
per task under each condition.

\paragraph{Implementation Details.}
GoWAM employs Wan2.2-TI2V-5B as the video expert
and a MoT-based ActionDiT as the action expert.
We train using AdamW with a learning rate of
$1\times10^{-4}$ and a global batch size of 128
for 10 epochs.
All experiments are conducted on NVIDIA A800 GPUs.
We set the distillation weight to $\lambda=0.5$
and construct visual targets using $K=4$
short-horizon future frames, augmented with
event-aligned subgoal frames.
Historical memory retains up to $N=4$
completed subtasks.
During training, we independently apply
a dropout probability of 0.5 to the auxiliary
historical text and current subtask text.
Additional implementation details are provided
in the supplementary material.

\begin{table}[t]
    \caption{
       Ablation study of GoWAM components on LIBERO-Plus.
    All variants share the same memory-free inference
    setting, taking the current observation and task
    instruction as input to predict actions.
    Success rates (\%) are reported across four
    task suites and overall (Total).
    Subgoal guidance provides substantial gains,
    while self-distillation further improves
    overall performance.
    }
    \label{tab:abl_arch}
    \tablestyle{2pt}{1.1}
    \begin{tabular}{cccccccc}
        \toprule
        \ablhead{Subgoal}{Guidance}
        & \ablhead{Historical}{Memory}
        & \ablhead{Self-}{Distill}
        & Spatial & Object & Goal & Long & Total \\
        \midrule

        \ablno & \ablno & \ablno
        & 67.86 & 77.44 & 61.44 & 58.83 & 66.34 \\

        \ablyes & \ablno & \ablno
        & \textbf{87.76} & 84.55 & 72.21 & 68.40 & 78.08 \\

        \ablyes & \ablyes & \ablno
        & \textbf{87.76} & 82.84 & 72.10 & 67.76 & 77.46 \\

        \rowcolor[RGB]{230,242,250}
        \ablyes & \ablyes & \ablyes
        & 87.18
        & \textbf{85.70}
        & \textbf{72.83}
        & \textbf{69.75}
        & \textbf{78.72} \\

        \bottomrule
    \end{tabular}
\end{table}

\subsection{Libero-Plus Benchmark}
Table~\ref{tab:liberoplus} compares GoWAM with
existing methods on LIBERO-Plus under seven
types of perturbations. Among methods without
prior embodied robot-data pre-training, GoWAM
achieves the highest overall success rate of
78.7\%, exceeding the strongest baseline,
SG-WAM, by 5.7 percentage points.
It also outperforms several pre-trained VLA
models, including X-VLA and VLA-JEPA, despite
not relying on prior large-scale robot-data
pre-training. These results demonstrate the
strong zero-shot robustness of GoWAM across
diverse environmental and task variations.

GoWAM performs particularly well under language, robot, and layout perturbations. On Language, it achieves a success rate of 93.2\%, surpassing both the strongest non-pre-trained baseline (90.6\%) and the best pre-trained model (88.1\%). Under Robot perturbations, GoWAM improves the success
rate from 64.3\% to 76.8\% over the strongest baseline
without prior robot-data pre-training, while its Layout
success rate increases from 79.2\% to 82.2\%. GoWAM also achieves the highest Noise robustness in the non-pre-trained group. These results indicate that GoWAM maintains reliable task execution under changes in instructions, robot configurations, and object layouts, supporting generalization beyond training conditions.

\subsection{Robodojo Benchmark}

Table~\ref{tab:robodojo_multitask} presents the
comparison between GoWAM and existing methods
on RoboDojo. GoWAM achieves the best overall
performance among methods without prior embodied
robot-data pre-training, with an average score
of 10.64 and a success rate of 7.25\%.
Compared with the strongest baseline, X-WAM,
these results represent relative improvements
of 38.4\% and 89.3\%, respectively.
GoWAM also surpasses several pre-trained
VLA models, including X-VLA and InternVLA-A1.5,
in average success rate, demonstrating its
competitive performance without relying on
prior large-scale robot-data pre-training.

The gains are especially evident in tasks
requiring long-horizon execution and precise
manipulation. On Long-Horizon tasks, GoWAM
improves the success rate from 9.08\% to
13.75\% over X-WAM, reaching performance
comparable to pre-trained models such as
$\pi_{0.5}$ and Spatial Forcing.
On Precision tasks, GoWAM achieves a success
rate of 11.00\%, more than twice that of
the strongest non-pre-trained baseline
(4.33\%). These improvements indicate that
GoWAM can better handle extended manipulation
sequences and fine-grained interactions,
supporting its effectiveness on complex
multi-stage tasks.

\begin{table}[t]
    \caption{
        Ablation on event-aligned visual targets
        on LIBERO-Plus.
        We compare four-frame short-horizon prediction,
        eight-frame extended-horizon prediction,
        and four short-horizon frames augmented with
        four event-aligned subgoal frames.
        Event-aligned supervision outperforms
        simply extending the prediction horizon,
        achieving the best overall performance.
    }
    \label{tab:abl_target}
    \tablestyle{3.2pt}{1.25}
    \begin{tabular}{lccccc}
        \toprule
        Visual Target
        & Spatial & Object & Goal & Long & Total \\
        \midrule

        Short-Horizon
        & 87.39 & \textbf{84.91}
        & 71.83 & 66.49 & 77.50 \\

        Extended-Horizon
        & 78.56 & 79.90
        & 69.90 & 64.39 & 73.10 \\

        \rowcolor[RGB]{230,242,250}
        Event-Aligned Subgoal
        & \textbf{87.76} & 84.55
        & \textbf{72.21} & \textbf{68.40}
        & \textbf{78.08} \\

        \bottomrule
    \end{tabular}
\end{table}

\subsection{Real-World Experiments}

Figure~\ref{fig:real_world_performance}
presents the real-world evaluation on three
manipulation tasks. GoWAM consistently
outperforms Fast-WAM and the
robot-data-pretrained $\pi_{0.5}$ in
both success rate and throughput.
On Microwave and Stack Plates, GoWAM achieves
a 100\% success rate, with throughputs of
76 and 122 successful completions per hour,
respectively. The advantage is particularly
pronounced on the challenging long-horizon
Pack Handbag task, where GoWAM achieves
a 70\% success rate, compared with 10\%
for Fast-WAM and 20\% for $\pi_{0.5}$.
Its throughput also reaches 24 successful
completions per hour, four times that of
$\pi_{0.5}$. These results highlight GoWAM's
ability to improve both execution reliability
and efficiency in real-world manipulation,
while retaining a memory-free inference pathway.

To further examine performance across
successive manipulation stages,
Figure~\ref{fig:handbag_subtask_comparison}
reports the coarse-grained subtask success
rates on Pack Handbag. GoWAM achieves
a 100\% success rate across the first
nine stages, consistently outperforming
both baselines throughout the sequence.
The final zipper-closing stage presents
the greatest challenge, where GoWAM
maintains a 70\% success rate, compared
with 40\% for $\pi_{0.5}$ and 15\%
for Fast-WAM. These results suggest that
GoWAM can maintain reliable execution
across multiple manipulation stages
while handling challenging fine-grained
interactions, demonstrating its effectiveness
on complex long-horizon tasks.

\subsection{Ablation Study}

\begin{table}[t]
    \caption{
    Ablation on subgoal construction strategies
    on LIBERO-Plus.
    We compare different ways of constructing
    visual subgoals, highlighting the importance
    of temporal alignment with short-horizon
    predictions.
    Our time-sorted construction achieves the
    best overall performance.
    }
    \label{tab:abl_construct}
    \tablestyle{3.9pt}{1.15}
    \begin{tabular}{lccccc}
        \toprule
        Subgoal Construction
        & Spatial & Object & Goal & Long & Total \\
        \midrule

        Subgoal Clip
        & 78.64 & \textbf{85.70}
        & 68.58 & 57.56 & 72.52 \\

        Repeated Subgoal
        & 83.85 & 82.21
        & 68.82 & 63.52 & 74.45 \\

        \rowcolor[RGB]{230,242,250}
        Ours (Time-Sorted)
        & \textbf{90.38} & 85.31
        & \textbf{71.79} & \textbf{66.30}
        & \textbf{78.26} \\

        \bottomrule
    \end{tabular}
\end{table}

\label{sec:ablation}


\paragraph{Ablation on Components.}
Table~\ref{tab:abl_arch} evaluates GoWAM's components on LIBERO-Plus. All variants use the same memory-free inference protocol, differing only in training configurations. Starting from the base model, subgoal guidance raises overall success from 66.34\% to 78.08\%, with notable gains on Spatial and Long tasks, demonstrating the value of subgoal supervision.

Adding historical memory without self-distillation slightly reduces success to 77.46\%, suggesting that memory alone does not benefit memory-free execution. In contrast, joint video--action self-distillation improves success to 78.72\%, achieving the best results on Object, Goal, and Long tasks. This indicates that self-distillation transfers task-progress knowledge from the memory-conditioned teacher to the memory-free student, leveraging historical context without inference-time memory.

\paragraph{Ablation on Event-Aligned Targets.}
Table~\ref{tab:abl_target} compares three visual prediction strategies on LIBERO-Plus. Short-Horizon predicts four future frames aligned with the action chunk. Extended-Horizon retains these frames and adds four distant future frames, whereas Event-Aligned Subgoal replaces the additional frames with four subgoal frames constructed as described in our method.

Extending the prediction horizon reduces overall success from 77.50\% to 73.10\%, indicating that longer-horizon prediction alone does not improve action learning. In contrast, event-aligned supervision achieves the highest overall success of 78.08\%, leading on Spatial, Goal, and Long tasks. These results highlight the value of subtask completion states over simply extending the prediction horizon.



\paragraph{Ablation on Subgoal Construction.}
Table~\ref{tab:abl_construct} compares
different subgoal construction strategies
on LIBERO-Plus. Subgoal Clip samples
intermediate frames from the current
observation to the subtask completion state,
achieving an overall success rate of 72.52\%.
Repeated Subgoal instead repeats the
completion frame without explicitly
aligning it with short-horizon predictions,
improving the overall success rate to 74.45\%.

In contrast, our time-sorted construction
explicitly preserves the temporal relationship
between short-horizon predictions and subgoal
frames, achieving the highest overall success
rate of 78.26\%. It also achieves the best
results on Spatial, Goal, and Long tasks,
with particularly strong gains on Spatial.
These findings suggest that effective
subgoal supervision depends not only on
predicting meaningful completion states,
but also on their temporal alignment
with short-horizon dynamics.


\paragraph{Ablation on Self-Distillation.}
Table~\ref{tab:abl_distill} investigates
the effect of video and action distillation
on transferring task-progress information
from the memory-conditioned teacher to
the memory-free student.
Compared with the no-distillation baseline
(77.02\%), video-only and action-only
distillation reduce the overall success
rate to 75.07\% and 75.99\%, respectively,
suggesting that distilling either modality
alone is insufficient to improve performance.

In contrast, joint video--action
velocity distillation achieves the
highest overall success rate of 78.70\%,
exceeding the no-distillation baseline
by 1.68 percentage points.
It also performs best on Spatial,
Object, and Goal tasks, with a
5.10-point gain on Goal.
These results suggest that joint
distillation transfers task-progress
information to the memory-free student
more effectively than either
objective alone.

\begin{table}[t]
    \caption{
         Ablation study of joint video--action
    self-distillation on LIBERO-Plus.
    KD denotes knowledge distillation.
    Joint distillation achieves the best
    overall performance.
    }
    \label{tab:abl_distill}
    \tablestyle{5.8pt}{1.1}
    \begin{tabular}{cc|ccccc}
        \toprule
        \ablhead{Video}{KD}
        & \ablhead{Action}{KD}
        & Spatial & Object & Goal & Long & Total \\
        \midrule

        \ablno & \ablno
        & 86.76 & 84.63 & 70.55
        & \textbf{66.77} & 77.02 \\

        \ablyes & \ablno
        & 84.68 & 84.75 & 68.89
        & 62.60 & 75.07 \\

        \ablno & \ablyes
        & 86.22 & 85.42 & 71.25
        & 61.69 & 75.99 \\

        \rowcolor[RGB]{230,242,250}
        \ablyes & \ablyes
        & \textbf{87.43}
        & \textbf{85.70}
        & \textbf{75.65}
        & 66.53
        & \textbf{78.70} \\

        \bottomrule
    \end{tabular}
\end{table}

\section{Conclusion}
\label{sec:conclusion}
In this work, we introduced GoWAM, a goal-aware World Action Model that enhances long-horizon manipulation through subgoal imagination. GoWAM combines short-horizon prediction with subtask completion-state supervision and employs self-distillation for memory-free inference. Experiments on simulation and real-world tasks demonstrate strong generalization, achieving 90\% overall real-world success.

\paragraph{Limitation.}
Due to resource constraints, we have not yet conducted large-scale robot-data pretraining. Exploring scalable pretraining and broader task generalization remains an important direction for future work.
{
    \small
    \bibliographystyle{ieeenat_fullname}
    \bibliography{main}

\begin{thebibliography}{50}
\providecommand{\natexlab}[1]{#1}
\providecommand{\url}[1]{\texttt{#1}}
\expandafter\ifx\csname urlstyle\endcsname\relax
  \providecommand{\doi}[1]{doi: #1}\else
  \providecommand{\doi}{doi: \begingroup \urlstyle{rm}\Url}\fi

\bibitem[Bi et~al.(2026)Bi, Tan, Xie, Wang, Huang, Liu, Zhao, Feng, Xiang, Rong, et~al.]{bi2026motus}
Hongzhe Bi, Hengkai Tan, Shenghao Xie, Zeyuan Wang, Shuhe Huang, Haitian Liu, Ruowen Zhao, Yao Feng, Chendong Xiang, Yinze Rong, et~al.
\newblock Motus: A unified latent action world model.
\newblock In \emph{Proceedings of the IEEE/CVF Conference on Computer Vision and Pattern Recognition}, pages 35101--35113, 2026.

\bibitem[Black et~al.(2024{\natexlab{a}})Black, Brown, Driess, Esmail, Equi, Finn, Fusai, Groom, Hausman, Ichter, et~al.]{black2024pi0}
Kevin Black, Noah Brown, Danny Driess, Adnan Esmail, Michael Equi, Chelsea Finn, Niccolo Fusai, Lachy Groom, Karol Hausman, Brian Ichter, et~al.
\newblock {$\pi_0$}: A vision-language-action flow model for general robot control.
\newblock \emph{arXiv preprint arXiv:2410.24164}, 2024{\natexlab{a}}.

\bibitem[Black et~al.(2024{\natexlab{b}})Black, Nakamoto, Atreya, Walke, Finn, Kumar, and Levine]{black2024zero}
Kevin Black, Mitsuhiko Nakamoto, Pranav Atreya, Homer Walke, Chelsea Finn, Aviral Kumar, and Sergey Levine.
\newblock Zero-shot robotic manipulation with pre-trained image-editing diffusion models.
\newblock In \emph{International Conference on Learning Representations}, pages 33431--33452, 2024{\natexlab{b}}.

\bibitem[Bu et~al.(2025)Bu, Yang, Cai, Gao, Ren, Yao, Luo, and Li]{bu2025univla}
Qingwen Bu, Yanting Yang, Jisong Cai, Shenyuan Gao, Guanghui Ren, Maoqing Yao, Ping Luo, and Hongyang Li.
\newblock Univla: Learning to act anywhere with task-centric latent actions.
\newblock \emph{arXiv preprint arXiv:2505.06111}, 2025.

\bibitem[Cai et~al.(2026)Cai, Ling, Chu, Liu, Kang, Liang, Xu, Mao, Zhang, Yang, et~al.]{cai2026aha}
Jisong Cai, Long Ling, Shiwei Chu, Zhongshan Liu, Jiayue Kang, Zhixuan Liang, Wenjie Xu, Yinan Mao, Weinan Zhang, Xiaokang Yang, et~al.
\newblock Aha-wam: Asynchronous horizon-adaptive world-action modeling with observation-guided context routing.
\newblock \emph{arXiv preprint arXiv:2606.09811}, 2026.

\bibitem[Cen et~al.(2025)Cen, Yu, Yuan, Jiang, Huang, Guo, Li, Song, Luo, Wang, et~al.]{cen2025worldvla}
Jun Cen, Chaohui Yu, Hangjie Yuan, Yuming Jiang, Siteng Huang, Jiayan Guo, Xin Li, Yibing Song, Hao Luo, Fan Wang, et~al.
\newblock Worldvla: Towards autoregressive action world model.
\newblock \emph{arXiv preprint arXiv:2506.21539}, 2025.

\bibitem[Chen et~al.(2026{\natexlab{a}})Chen, Wang, Chen, Chen, Gao, Tang, Li, Liu, Yao, Li, et~al.]{chen2026lawam}
Jialei Chen, Kai Wang, Kang Chen, Shuaihang Chen, Feng Gao, Wenhao Tang, Zhiyuan Li, Weilin Liu, Zhuyu Yao, Boxun Li, et~al.
\newblock Lawam: Latent world action models for efficient dynamics-aware robot policies.
\newblock \emph{arXiv preprint arXiv:2606.15768}, 2026{\natexlab{a}}.

\bibitem[Chen et~al.(2026{\natexlab{b}})Chen, Chen, Li, Tang, Su, Lu, Wan, Chen, Liu, Yan, et~al.]{chen2026robodojo}
Tianxing Chen, Yue Chen, Zixuan Li, Junyuan Tang, Kailun Su, Haoran Lu, Weijie Wan, Baijun Chen, Songling Liu, Haowen Yan, et~al.
\newblock Robodojo: A unified sim-and-real benchmark for comprehensive evaluation of generalist robot manipulation policies.
\newblock \emph{arXiv preprint arXiv:2607.04434}, 2026{\natexlab{b}}.

\bibitem[{Dexmal}(2026)]{dexmal2026opendm}
{Dexmal}.
\newblock {OpenDM}: An open-world foundation model for general-purpose embodied intelligence.
\newblock \url{https://github.com/dexmal/opendm}, 2026.
\newblock DM0.5.

\bibitem[Du et~al.(2023)Du, Yang, Dai, Dai, Nachum, Tenenbaum, Schuurmans, and Abbeel]{du2023learning}
Yilun Du, Sherry Yang, Bo Dai, Hanjun Dai, Ofir Nachum, Josh Tenenbaum, Dale Schuurmans, and Pieter Abbeel.
\newblock Learning universal policies via text-guided video generation.
\newblock \emph{Advances in neural information processing systems}, 36:\penalty0 9156--9172, 2023.

\bibitem[Fei et~al.(2025)Fei, Wang, Shi, Dai, Cai, Qian, Ji, He, Zhang, Fei, et~al.]{fei2025libero}
Senyu Fei, Siyin Wang, Junhao Shi, Zihao Dai, Jikun Cai, Pengfang Qian, Li Ji, Xinzhe He, Shiduo Zhang, Zhaoye Fei, et~al.
\newblock Libero-plus: In-depth robustness analysis of vision-language-action models.
\newblock \emph{arXiv preprint arXiv:2510.13626}, 2025.

\bibitem[Guo et~al.(2026)Guo, Yan, Zhong, Zhang, Yang, Lu, Chen, Wang, Deng, Yang, et~al.]{guo2026video}
Yanjiang Guo, Haodong Yan, Zhide Zhong, Zhongru Zhang, Qingyuan Yang, Qingzhou Lu, Xiaoyu Chen, Yen-Jen Wang, Shuying Deng, Chenghan Yang, et~al.
\newblock Video prediction policy 2: Predict better, act better.
\newblock \emph{arXiv preprint arXiv:2610.10270}, 2026.

\bibitem[Han et~al.(2026)Han, Jeon, Jung, Zurbr{\"u}gg, An, Portela, Hutter, Pollefeys, Kim, and Hong]{han2026geometric}
Jisang Han, Seonghu Jeon, Jaewoo Jung, Ren{\'e} Zurbr{\"u}gg, Honggyu An, Tifanny Portela, Marco Hutter, Marc Pollefeys, Seungryong Kim, and Sunghwan Hong.
\newblock Geometric action model for robot policy learning.
\newblock \emph{arXiv preprint arXiv:2606.17046}, 2026.

\bibitem[Hatch et~al.(2025)Hatch, Balakrishna, Mees, Nair, Park, Wulfe, Itkina, Eysenbach, Levine, Kollar, et~al.]{hatch2025ghil}
Kyle~B Hatch, Ashwin Balakrishna, Oier Mees, Suraj Nair, Seohong Park, Blake Wulfe, Masha Itkina, Benjamin Eysenbach, Sergey Levine, Thomas Kollar, et~al.
\newblock Ghil-glue: Hierarchical control with filtered subgoal images.
\newblock In \emph{2025 IEEE International Conference on Robotics and Automation (ICRA)}, pages 9516--9524. IEEE, 2025.

\bibitem[Huang et~al.(2026)Huang, Zhang, Liu, Liu, Yang, Mao, Wang, Xiao, Lin, Hu, et~al.]{huang2026long}
Wei Huang, Bohan Zhang, Chenzhi Liu, Isabella Liu, Shuai Yang, Weian Mao, Luozhou Wang, Yicheng Xiao, Weifeng Lin, Qixin Hu, et~al.
\newblock Long-wam: Scaling the context of world-action models.
\newblock \emph{arXiv preprint arXiv:2610.10528}, 2026.

\bibitem[Kim et~al.(2025)Kim, Finn, and Liang]{kim2025fine}
Moo~Jin Kim, Chelsea Finn, and Percy Liang.
\newblock Fine-tuning vision-language-action models: Optimizing speed and success.
\newblock \emph{arXiv preprint arXiv:2502.19645}, 2025.

\bibitem[Kim et~al.(2026)Kim, Gao, Lin, Lin, Ge, Lam, Liang, Song, Liu, Finn, et~al.]{kim2026cosmos}
Moo~Jin Kim, Yihuai Gao, Tsung-Yi Lin, Yen-Chen Lin, Yunhao Ge, Grace Lam, Percy Liang, Shuran Song, Ming-Yu Liu, Chelsea Finn, et~al.
\newblock Cosmos policy: Fine-tuning video models for visuomotor control and planning.
\newblock \emph{arXiv preprint arXiv:2601.16163}, 2026.

\bibitem[Li et~al.(2026)Li, Song, Zhao, Wang, Ding, Wang, Zeng, and Li]{li2026spatial}
Fuhao Li, Wenxuan Song, Han Zhao, Jingbo Wang, Pengxiang Ding, Donglin Wang, Long Zeng, and Haoang Li.
\newblock Spatial forcing: Implicit spatial representation alignment for vision-language-action model.
\newblock In \emph{International Conference on Learning Representations}, pages 132324--132345, 2026.

\bibitem[Liao et~al.(2026)Liao, Zhou, Huang, Yang, Chen, Jiang, Hu, Liu, Luo, Chen, et~al.]{liao2026genie}
Yue Liao, Pengfei Zhou, Siyuan Huang, Donglin Yang, Shengcong Chen, Yuxin Jiang, Yue Hu, Si Liu, Jianlan Luo, Liliang Chen, et~al.
\newblock Genie envisioner: A unified world foundation platform for robotic manipulation.
\newblock In \emph{International Conference on Learning Representations}, pages 88446--88463, 2026.

\bibitem[Liu et~al.(2026)Liu, Dong, Ye, Yuan, Jiang, Yang, Cao, Liu, Sun, Guo, et~al.]{liu2026g0}
Yicheng Liu, Zibin Dong, Baijun Ye, Tianyuan Yuan, Tao Jiang, Anqi Yang, Shicheng Cao, Haonan Liu, Yue Sun, Zihan Guo, et~al.
\newblock G0. 5: One autoregressive stream for robot reasoning and action.
\newblock \emph{arXiv preprint arXiv:2608.11739}, 2026.

\bibitem[Lv et~al.(2026)Lv, Li, Li, Kong, Wang, Yi, Nie, Wang, Zhu, Ni, et~al.]{lv2026viva}
Jindi Lv, Hao Li, Jie Li, Fankun Kong, Yang Wang, Pengfei Yi, Yifei Nie, Xiaofeng Wang, Zheng Zhu, Chaojun Ni, et~al.
\newblock Viva: A video-generative value model for robot reinforcement learning.
\newblock \emph{arXiv preprint arXiv:2604.08168}, 2026.

\bibitem[Ma et~al.(2026)Ma, Cai, Xu, Li, Yang, Tian, Cao, Zhu, Qiu, Yang, et~al.]{ma2026internvla}
Haoxiang Ma, Junhao Cai, Xiaoxu Xu, Hao Li, Yuyin Yang, Yang Tian, Jiafei Cao, Hongrui Zhu, Zherui Qiu, Yuqiang Yang, et~al.
\newblock Internvla-a1. 5: Unifying understanding, latent foresight, and action for compositional generalization.
\newblock \emph{arXiv preprint arXiv:2607.04988}, 2026.

\bibitem[Ni et~al.(2026)Ni, Zhou, Zhou, Liu, Wang, Zhu, Wang, Deng, Ye, Li, et~al.]{ni2026gigaworld}
Chaojun Ni, Xinyu Zhou, Yukun Zhou, Jingyu Liu, Xiaofeng Wang, Zheng Zhu, Yang Wang, Qiuping Deng, Yun Ye, Hao Li, et~al.
\newblock Gigaworld-policy: An efficient action-centered world--action model.
\newblock In \emph{European Conference on Computer Vision}, pages 315--333. Springer, 2026.

\bibitem[Ni et~al.(2024)Ni, Hao, Wu, Kou, Liu, Zheng, Wang, and Zhuang]{ni2024generate}
Fei Ni, Jianye Hao, Shiguang Wu, Longxin Kou, Jiashun Liu, Yan Zheng, Bin Wang, and Yuzheng Zhuang.
\newblock Generate subgoal images before act: Unlocking the chain-of-thought reasoning in diffusion model for robot manipulation with multimodal prompts.
\newblock In \emph{2024 IEEE/CVF Conference on Computer Vision and Pattern Recognition (CVPR)}, pages 13991--14000. IEEE, 2024.

\bibitem[{Physical Intelligence} et~al.(2025){Physical Intelligence}, Black, Brown, Darpinian, Dhabalia, Driess, Esmail, Equi, Finn, Fusai, et~al.]{intelligence2025pi_}
{Physical Intelligence}, Kevin Black, Noah Brown, James Darpinian, Karan Dhabalia, Danny Driess, Adnan Esmail, Michael Equi, Chelsea Finn, Niccolo Fusai, et~al.
\newblock {$\pi_{0.5}$}: A vision-language-action model with open-world generalization.
\newblock \emph{arXiv preprint arXiv:2504.16054}, 2025.

\bibitem[{Physical Intelligence} et~al.(2026){Physical Intelligence}, Bo, Amin, Aniceto, Balakrishna, Balke, Black, Bokinsky, Cao, Charbonnier, et~al.]{intelligence2026pi}
{Physical Intelligence}, Ai Bo, Ali Amin, Raichelle Aniceto, Ashwin Balakrishna, Greg Balke, Kevin Black, George Bokinsky, Shihao Cao, Thomas Charbonnier, et~al.
\newblock {$\pi_{0.7}$}: A steerable generalist robotic foundation model with emergent capabilities.
\newblock \emph{arXiv preprint arXiv:2604.15483}, 2026.

\bibitem[Shang et~al.(2025)Shang, Jin, Ma, Zhang, Gao, Wu, and Li]{shang2025longscape}
Yu Shang, Lei Jin, Yiding Ma, Xin Zhang, Chen Gao, Wei Wu, and Yong Li.
\newblock Longscape: Advancing long-horizon embodied world models with context-aware moe.
\newblock \emph{arXiv preprint arXiv:2509.21790}, 2025.

\bibitem[Sun et~al.(2026)Sun, Zhang, Qi, Ren, Liu, Zhu, Sun, Jin, and Chen]{sun2026vla}
Jingwen Sun, Wenyao Zhang, Zekun Qi, Shaojie Ren, Zezhi Liu, Hanxin Zhu, Guangzhong Sun, Xin Jin, and Zhibo Chen.
\newblock Vla-jepa: Enhancing vision-language-action model with latent world model.
\newblock In \emph{European Conference on Computer Vision}, pages 478--497. Springer, 2026.

\bibitem[Tan et~al.(2025)Tan, Dou, Zhao, and Kr{\"a}henb{\"u}hl]{tan2025interactive}
Shuhan Tan, Kairan Dou, Yue Zhao, and Philipp Kr{\"a}henb{\"u}hl.
\newblock Interactive post-training for vision-language-action models.
\newblock \emph{arXiv preprint arXiv:2505.17016}, 2025.

\bibitem[Team et~al.(2026{\natexlab{a}})Team, Wang, Li, Ni, Huang, Zhao, Li, Li, Lv, Liu, et~al.]{team2026gigabrain05}
GigaBrain Team, Boyuan Wang, Bohan Li, Chaojun Ni, Guan Huang, Guosheng Zhao, Hao Li, Jie Li, Jindi Lv, Jingyu Liu, et~al.
\newblock Gigabrain-0.5 m*: a vla that learns from world model-based reinforcement learning.
\newblock \emph{arXiv preprint arXiv:2602.12099}, 2026{\natexlab{a}}.

\bibitem[Team et~al.(2026{\natexlab{b}})Team, Ye, Sun, Jin, Cheng, Shi, Shang, Zhang, Huang, Wang, et~al.]{team2026gigabrain07}
GigaBrain Team, Angen Ye, Axiang Sun, Can Jin, Chenxi Cheng, Chong Shi, Dengke Shang, Dingqian Zhang, Guan Huang, Guangqiang Wang, et~al.
\newblock Gigabrain-0.7: Scaling embodied foundation models to emergent capabilities with a three-system architecture.
\newblock \emph{arXiv preprint arXiv:2608.15875}, 2026{\natexlab{b}}.

\bibitem[Team et~al.(2026{\natexlab{c}})Team, Guo, Jin, Li, Li, Li, Liu, Peng, Qin, Su, et~al.]{team2026xiaomi}
Xiaomi~Robotics Team, Jun Guo, Piaopiao Jin, Jason Li, Peiyan Li, Yingyan Li, Futeng Liu, Wanli Peng, Optimus Qin, Yifei Su, et~al.
\newblock Xiaomi-robotics-1: Scaling vision-language-action models with over 100k hours of real-world trajectories.
\newblock \emph{arXiv preprint arXiv:2607.15330}, 2026{\natexlab{c}}.

\bibitem[Wang et~al.(2026{\natexlab{a}})Wang, An, Zhang, Dai, Xu, Cui, Wang, Yang, Chen, Zhou, et~al.]{wang2026glancewam}
Linhan Wang, Zijian An, Mingyuan Zhang, Chen Dai, Yi Xu, Can Cui, Jiayan Wang, Zichong Yang, Yinlin Chen, Lifeng Zhou, et~al.
\newblock Glancewam: Sparse test-time imagination for world-action models.
\newblock \emph{arXiv preprint arXiv:2608.23927}, 2026{\natexlab{a}}.

\bibitem[Wang et~al.(2026{\natexlab{b}})Wang, Hu, Qian, Jiang, Wu, Yan, Jing, Hao, Wang, Niu, et~al.]{wang2026st}
Mingxin Wang, Bin Hu, Bin Qian, Kaitao Jiang, Haoning Wu, Feng Yan, Bowen Jing, Ruiyang Hao, Enyi Wang, Kangning Niu, et~al.
\newblock St-wam: Semantic-temporal world action model for robust manipulation under visual distribution shifts.
\newblock \emph{arXiv preprint arXiv:2607.28993}, 2026{\natexlab{b}}.

\bibitem[Wang et~al.(2026{\natexlab{c}})Wang, Huang, Li, Zhang, Liang, Jin, Chen, Chi, Zhou, Yu, et~al.]{wang2026openwam}
Yuran Wang, Siqiao Huang, Mingleyang Li, Chenhao Zhang, Jiaqi Liang, Weiyang Jin, Yue Chen, Xuemin Chi, Donghao Zhou, Qize Yu, et~al.
\newblock Openwam: An open, modular exploration towards systematic world-action model pretraining.
\newblock \emph{arXiv preprint arXiv:2609.07398}, 2026{\natexlab{c}}.

\bibitem[Yang et~al.(2026{\natexlab{a}})Yang, Song, Wang, Sheng, Fang, Zhou, He, Yan, Chen, Sun, et~al.]{yang20264d}
Lishan Yang, Wenxuan Song, Xi Wang, Pingyue Sheng, Zheng Fang, Ziyang Zhou, Junjie He, Haodong Yan, Jiayi Chen, Nan Sun, et~al.
\newblock 4d-wam: Infusing spatiotemporal awareness into world action models through trajectory fields.
\newblock \emph{arXiv preprint arXiv:2608.08023}, 2026{\natexlab{a}}.

\bibitem[Yang et~al.(2026{\natexlab{b}})Yang, Liu, Kou, Chen, Hu, Zhou, Zhao, Wei, Xia, Li, et~al.]{yang2026world}
Yi Yang, Zhihong Liu, Siqi Kou, Yiyang Chen, Yanzhe Hu, Jianbo Zhou, Boyuan Zhao, Zhijie Wei, Xiao Xia, Xueqi Li, et~al.
\newblock World-language-action model for unified world modeling, language reasoning, and action synthesis.
\newblock \emph{arXiv preprint arXiv:2606.05979}, 2026{\natexlab{b}}.

\bibitem[Ye et~al.(2026{\natexlab{a}})Ye, Gao, Yang, Zheng, Wang, Chen, Chen, Chen, Liu, and Jia]{ye2026starvla}
Jinhui Ye, Ning Gao, Senqiao Yang, Jinliang Zheng, Zixuan Wang, Yuxin Chen, Pengguang Chen, Yilun Chen, Shu Liu, and Jiaya Jia.
\newblock Starvla-$\alpha$: Reducing complexity in vision-language-action systems.
\newblock In \emph{European Conference on Computer Vision}, pages 351--369. Springer, 2026{\natexlab{a}}.

\bibitem[Ye et~al.(2026{\natexlab{b}})Ye, Ge, Zheng, Gao, Yu, Kurian, Indupuru, Tan, Zhu, Xiang, et~al.]{ye2026world}
Seonghyeon Ye, Yunhao Ge, Kaiyuan Zheng, Shenyuan Gao, Sihyun Yu, George Kurian, Suneel Indupuru, You~Liang Tan, Chuning Zhu, Jiannan Xiang, et~al.
\newblock World action models are zero-shot policies.
\newblock \emph{arXiv preprint arXiv:2602.15922}, 2026{\natexlab{b}}.

\bibitem[Yu et~al.(2026)Yu, Yuan, Zhang, Chen, Feng, Baldonado, Cousins, Fei-Fei, Wu, and Adeli]{yu2026openwam}
Heng Yu, David~D Yuan, Juze Zhang, Changan Chen, Yao Feng, Michelle Baldonado, Steve Cousins, Li Fei-Fei, Jiajun Wu, and Ehsan Adeli.
\newblock Openwam: An open framework for composable world-action models.
\newblock \emph{arXiv preprint arXiv:2610.07922}, 2026.

\bibitem[Yuan et~al.(2026{\natexlab{a}})Yuan, Zhao, Shi, Jiang, Guo, Liu, Liu, Sui, and Wang]{yuan2026dreamwam}
Shanglin Yuan, Weiheng Zhao, Xin Shi, Haoyi Jiang, Xianda Guo, Liu Liu, Wenyu Liu, Wei Sui, and Xinggang Wang.
\newblock Dreamwam: Beyond rgb future prediction for world action models.
\newblock \emph{arXiv preprint arXiv:2608.04996}, 2026{\natexlab{a}}.

\bibitem[Yuan et~al.(2026{\natexlab{b}})Yuan, Dong, Liu, and Zhao]{yuan2026fast}
Tianyuan Yuan, Zibin Dong, Yicheng Liu, and Hang Zhao.
\newblock Fast-wam: Do world action models need test-time future imagination?
\newblock \emph{arXiv preprint arXiv:2603.16666}, 2026{\natexlab{b}}.

\bibitem[Zhang et~al.(2026{\natexlab{a}})Zhang, An, Frost, Wang, Liu, Zhang, Drozdzal, and Bar]{zhang2026world}
Fei Zhang, Zhaochong An, Duncan Frost, Yikai Wang, Pengfei Liu, Ya Zhang, Michal Drozdzal, and Amir Bar.
\newblock World action modeling with progressive visual planning.
\newblock \emph{arXiv preprint arXiv:2610.02508}, 2026{\natexlab{a}}.

\bibitem[Zhang et~al.(2026{\natexlab{b}})Zhang, Xiang, Lin, Huang, Wang, Zhong, Dong, Wu, Rao, Zhang, et~al.]{zhang2026hy}
He Zhang, Lingzhu Xiang, Haitao Lin, Zeyu Huang, Minghui Wang, Dingyan Zhong, Yubo Dong, Yihao Wu, Yongming Rao, Dongsheng Zhang, et~al.
\newblock Hy-embodied-0.5-vla: From vision-language-action models to a real-world robot learning stack.
\newblock \emph{arXiv preprint arXiv:2606.14409}, 2026{\natexlab{b}}.

\bibitem[Zhang et~al.(2026{\natexlab{c}})Zhang, Li, Zhang, Yang, Luo, Li, Wang, Wang, Shao, Xu, et~al.]{zhang2026native}
Qihang Zhang, Lin Li, Luyao Zhang, Shuai Yang, Yiming Luo, Shuaiting Li, Ruilin Wang, Junke Wang, Jiahao Shao, Gangwei Xu, et~al.
\newblock Native video-action pretraining for generalizable robot control.
\newblock \emph{arXiv preprint arXiv:2607.08639}, 2026{\natexlab{c}}.

\bibitem[Zhao et~al.(2026{\natexlab{a}})Zhao, Zhang, Su, Wang, Li, Yang, Tay, Ang~Jr, and Zhu]{zhao2026sg}
Ruiteng Zhao, Zhengshen Zhang, Yue Su, Wenshuo Wang, Jiahui Li, Zhiyuan Yang, Francis~EH Tay, Marcelo~H Ang~Jr, and Haiyue Zhu.
\newblock Sg-wam: Self-guided world modeling in geometry-aware policy space.
\newblock \emph{arXiv preprint arXiv:2608.01397}, 2026{\natexlab{a}}.

\bibitem[Zhao et~al.(2026{\natexlab{b}})Zhao, Jiang, Shi, Liu, Huang, Su, Sui, and Wang]{zhao2026faster}
Weiheng Zhao, Haoyi Jiang, Xin Shi, Liu Liu, Fan Huang, Zhizhong Su, Wei Sui, and Xinggang Wang.
\newblock Faster-wam: Efficient inference-time future conditioning for robust world action models.
\newblock \emph{arXiv preprint arXiv:2608.04404}, 2026{\natexlab{b}}.

\bibitem[Zheng et~al.(2026)Zheng, Li, Wang, Liu, Kang, Feng, Zheng, Zou, Chen, Zeng, et~al.]{zheng2026x}
Jinliang Zheng, Jianxiong Li, Zhihao Wang, Dongxiu Liu, Xirui Kang, Yuchun Feng, Yinan Zheng, Jiayin Zou, Yilun Chen, Jia Zeng, et~al.
\newblock X-vla: Soft-prompted transformer as scalable cross-embodiment vision-language-action model.
\newblock In \emph{International Conference on Learning Representations}, pages 60580--60606, 2026.

\bibitem[Zhou et~al.(2026)Zhou, Zhang, Xu, Fan, Zhao, Wang, Luo, Yang, Zhu, Shen, et~al.]{zhou2026zero}
Jiaming Zhou, Qihang Zhang, Gangwei Xu, Cunxin Fan, Yujie Zhao, Ruilin Wang, Yiming Luo, Shuai Yang, Xing Zhu, Yujun Shen, et~al.
\newblock Zero-wam: In-context world-action modeling from human videos for open-ended task generalization.
\newblock \emph{arXiv preprint arXiv:2608.26103}, 2026.

\bibitem[Zhu et~al.(2025)Zhu, Yu, Feng, Burchfiel, Shah, and Gupta]{zhu2025unified}
Chuning Zhu, Raymond Yu, Siyuan Feng, Benjamin Burchfiel, Paarth Shah, and Abhishek Gupta.
\newblock Unified world models: Coupling video and action diffusion for pretraining on large robotic datasets.
\newblock \emph{arXiv preprint arXiv:2504.02792}, 2025.

\end{thebibliography}
}
\clearpage
\setcounter{page}{1}
\maketitlesupplementary

\begin{table*}[t!]
\centering
\caption{
Training and inference configurations across simulation
benchmarks and real-world manipulation tasks.
All experiments use 10 training epochs and a global batch
size of 128. Acc. denotes gradient accumulation steps.
}
\label{tab:implementation}
\tablestyle{8pt}{1.25}
\begin{tabular}{lccccccccc}
\toprule
Benchmark
& Steps
& GPUs
& Batch/GPU $\times$ Acc.
& Views
& Resolution
& State/Action
& Horizon
& Exec.
& $\Delta$ \\
\midrule
LIBERO-Plus
& 21,350 & 8 & $4\times4$ & 2
& $224\times448$ & $8/7$ & 32 & 10 & 8 \\
RoboDojo
& 145,010 & 32 & $4\times1$ & 3
& $256\times416$ & $16/16$ & 32 & 24 & 8 \\
\midrule
Microwave
& 27,880 & 8 & $16\times1$ & 3
& $384\times320$ & $14/14$ & 50 & 32 & 12 \\
Stack Plates
& 19,740 & 8 & $4\times4$ & 3
& $384\times320$ & $14/14$ & 50 & 32 & 12 \\
Pack Handbag
& 69,510 & 32 & $4\times1$ & 3
& $384\times320$ & $14/14$ & 50 & 32 & 12 \\
\bottomrule
\end{tabular}
\end{table*}

\begin{figure*}[t!]
    \centering
    \includegraphics[width=1.0\linewidth]{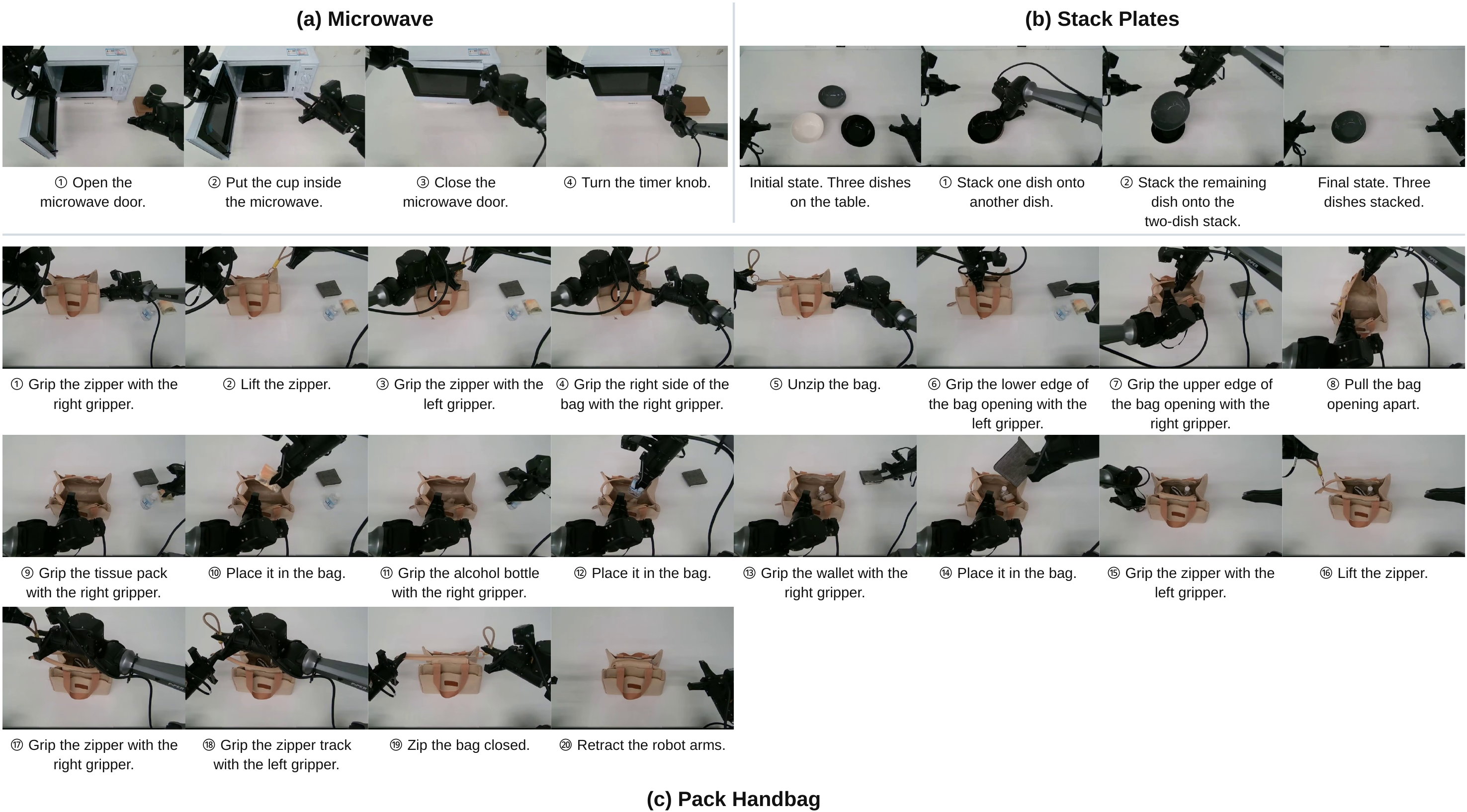}
        
\caption{Subtask decomposition of three real-world manipulation tasks.
(a) Microwave consists of 4 subtasks.
(b) Stack Plates consists of 2 subtasks.
(c) Pack Handbag consists of 20 subtasks.
Each subtask represents a distinct manipulation stage with
a corresponding visual subgoal for training GoWAM.}

    \label{fig:real_subtasks}
\end{figure*}

\section{Datasets}
\label{sec:datasets}

\noindent\textbf{LIBERO-Plus.}
LIBERO-Plus extends the LIBERO benchmark to evaluate
policy robustness under diverse perturbations.
It considers seven perturbation dimensions:
camera, robot, language, lighting, background,
noise, and object layout.
These perturbations introduce variations in visual
observations, robot configurations, and task instructions,
providing a comprehensive evaluation of robustness
beyond the original task settings.
The tasks contain 1--6 subgoals, allowing us to
evaluate goal-aware action learning across different
levels of task complexity.

\noindent\textbf{RoboDojo.}
RoboDojo provides a diverse set of manipulation tasks
organized into five evaluation categories:
Generalization, Precision, Long-Horizon, Memory,
and Open.
Compared with LIBERO-Plus, RoboDojo places greater
emphasis on complex manipulation behaviors,
particularly fine-grained interactions and extended
sequences of dependent actions.
Its tasks involve up to 15 subgoals, making it
suitable for evaluating the ability of GoWAM to
maintain task progress over long horizons.
We report both the benchmark score and task
success rate following the RoboDojo evaluation protocol.

\noindent\textbf{Real-World Data.}
Figure~\ref{fig:real_subtasks} illustrates the
fine-grained subtask decomposition of our three
real-world manipulation tasks.
Each subtask is associated with a completion frame,
which serves as the visual subgoal for training GoWAM.
This decomposition provides explicit supervision
of intermediate task completion states,
particularly for long-horizon manipulation.

\section{Implementation Details}
\label{app:implementation}

\noindent\textbf{Training Configuration.}
GoWAM employs Wan2.2-TI2V-5B as the video expert and an
MoT-based ActionDiT as the action expert.
All models are trained for 10 epochs using AdamW
($\beta_1=0.9$, $\beta_2=0.95$, weight decay $0.01$)
with a global batch size of 128.
The learning rate is initialized at $1\times10^{-4}$,
with 5\% linear warmup followed by cosine decay to $1\times10^{-6}$.
We use BF16 precision, gradient clipping at $1.0$,
and DeepSpeed ZeRO-1.
The distillation weight is set to $\lambda=0.5$,
and historical memory retains up to $N=4$ completed subtasks.

\noindent\textbf{Benchmark-Specific Settings.}
Table~\ref{tab:implementation} summarizes the training
configurations, observation dimensions, and action horizons
across all benchmarks.
For LIBERO-Plus and RoboDojo, we sample $K=4$
short-horizon future frames with $\Delta=8$.
For real-world manipulation, we use $\Delta=12$.
For visual supervision, four fixed-offset future frames
are combined with the current subtask completion frame
and three repetitions of the temporally latest target,
forming an eight-frame sequence ordered by timestamp.

\noindent\textbf{Inference Protocol.}
At inference, GoWAM uses 10 denoising steps and takes only
the current visual observation, proprioceptive state,
and task instruction as inputs, without historical memory
or subtask text.

\noindent\textbf{Subtask Annotation.}
We use a Codex-assisted annotation pipeline to segment
robot demonstrations into semantically meaningful subtasks.
For each task, we establish consistent subtask descriptions
and completion criteria from representative demonstrations.
Candidate subtask boundaries are identified from changes
in gripper states and end-effector motion, and refined
using multi-view visual observations to verify subtask
completion.
We further check temporal consistency and review
ambiguous boundaries.
The final frame of each annotated subtask serves as
the visual subgoal for all timesteps within that subtask.

\section{Further Experiments}
\label{sec:datasets}

\begin{figure*}[t!]
    \centering
    \includegraphics[width=1.0\linewidth]{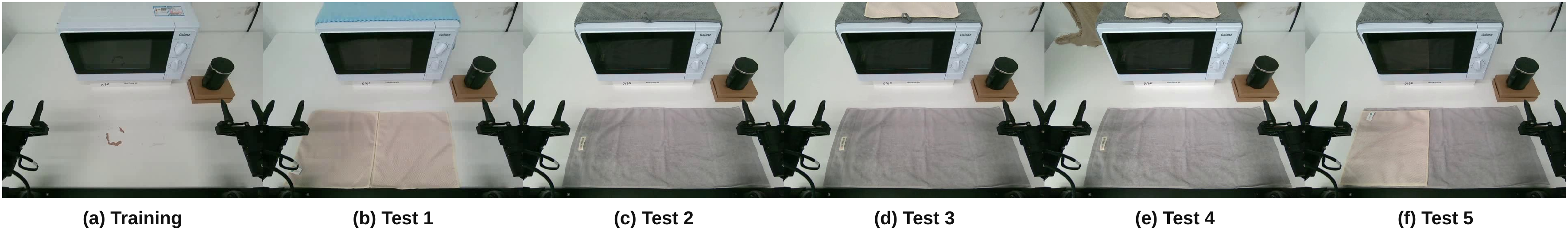}
   
\caption{Environmental generalization settings for the Microwave task.
(a) Training environment.
(b)--(f) Five test environments featuring diverse
visual appearances and background configurations,
used to evaluate robustness to environmental changes.}

    \label{fig:env_settings}
\end{figure*}

\begin{figure}[htbp]
    \centering
    \includegraphics[width=1.0\linewidth]{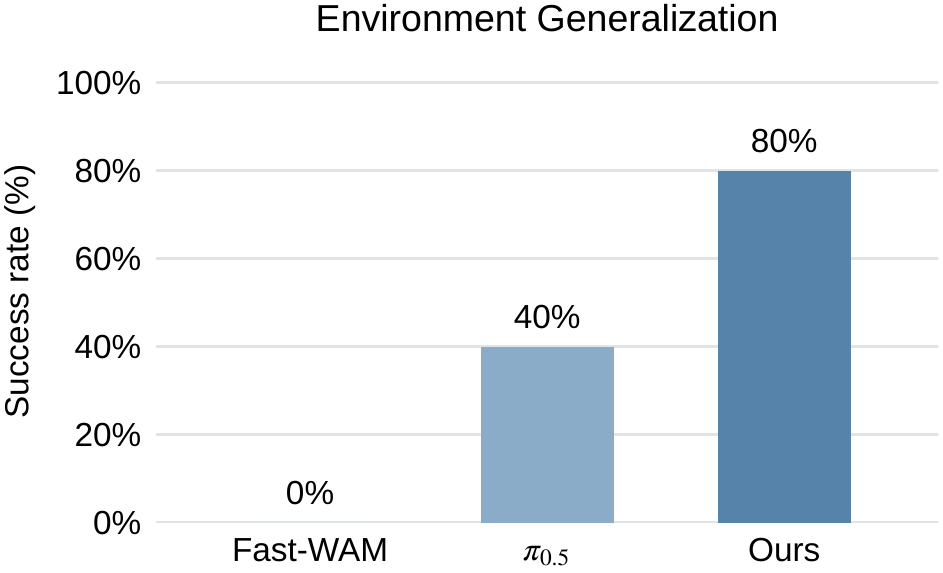}

\caption{Environmental generalization on the Microwave task.
GoWAM demonstrates stronger robustness to environmental
perturbations than baseline methods across five unseen environments.}

    \label{fig:env_results}
\end{figure}

\paragraph{Environment Generalization.}
Since GoWAM is trained without large-scale robot data
pre-training, we focus on generalization to unseen
environments rather than zero-shot transfer to novel tasks.
Specifically, we evaluate GoWAM on the Microwave task
across five unseen environments with varying visual
appearances, as illustrated in Fig.~\ref{fig:env_settings}.
Fig.~\ref{fig:env_results} presents the comparison with
Fast-WAM and $\pi_{0.5}$.
GoWAM achieves an 80\% success rate, outperforming
$\pi_{0.5}$ at 40\% and Fast-WAM at 0\%.
These results highlight the robustness of GoWAM to
unseen environmental variations, even without
large-scale robot data pre-training.

\paragraph{Explicit Memory vs. Self-Distillation.}
To investigate whether historical memory can be directly
exploited at inference without self-distillation, we
construct oracle memory using privileged simulator states.
Specifically, we detect subtask completion events through
simulator predicates and record the corresponding visual
observations, following the same memory format as training.

As shown in Table~\ref{tab:explicit_memory}, providing
oracle memory at inference yields an overall success
rate of 77.41\%, comparable to 77.46\% without memory.
In contrast, joint video--action self-distillation
achieves a higher success rate of 78.72\% without
requiring historical memory at inference.
One possible explanation is that the model can optimize
the standard prediction objectives by relying primarily
on current observations, potentially limiting its
utilization of historical memory.
Self-distillation instead provides explicit supervision
through memory-guided video and action predictions,
facilitating the transfer of memory-guided predictive
knowledge into the memory-free policy.

\begin{table}[t]
    \caption{
  Comparison of explicit memory conditioning
    and self-distillation on LIBERO-Plus.
    Oracle memory provides no overall improvement,
    whereas self-distillation achieves the best overall
    performance with memory-free inference.
    }
    \label{tab:explicit_memory}
    \tablestyle{4pt}{1.25}
    \begin{tabular}{cc|ccccc}
        \toprule
        \ablhead{Oracle}{Memory}
        & \ablhead{Self-}{Distill.}
        & Spatial & Object & Goal & Long & Total \\
        \midrule

        \ablno & \ablno
        & \textbf{87.76} & 82.84
        & 72.10 & 67.76 & 77.46 \\

        \ablyes & \ablno
        & 86.64 & 83.40
        & 72.17 & 68.00 & 77.41 \\

        \rowcolor[RGB]{230,242,250}
        \ablno & \ablyes
        & 87.18 & \textbf{85.70}
        & \textbf{72.83} & \textbf{69.75}
        & \textbf{78.72} \\

        \bottomrule
    \end{tabular}
\end{table}

\paragraph{Ablation on Type Embedding.} Table~\ref{tab:abl_type} evaluates the effect of
type embeddings by removing all three learnable
embeddings while keeping the remaining architecture
unchanged.
Incorporating type embeddings improves the overall
success rate from 78.12\% to 78.72\%, with gains
of 3.17 and 1.54 percentage points on Object and
Goal tasks, respectively.
Although the benefits vary across task suites,
these results suggest that explicitly distinguishing
short-horizon dynamics, subgoal states, and historical
memory facilitates the learning of complementary
visual information for goal-aware action prediction.

\begin{table}[htbp]
    \caption{
        Ablation on type embedding on LIBERO-Plus.
        Incorporating type embeddings improves
        overall performance, particularly on
        Object and Goal tasks.
    }
    \label{tab:abl_type}
    \tablestyle{4pt}{1.25}
    \begin{tabular}{lccccc}
        \toprule
        Configuration
        & Spatial & Object & Goal & Long & Total \\
        \midrule

        w/o Type Embedding
        & \textbf{89.38} & 82.53
        & 71.29 & \textbf{69.99} & 78.12 \\

        \rowcolor[RGB]{230,242,250}
        w/ Type Embedding
        & 87.18 & \textbf{85.70}
        & \textbf{72.83} & 69.75
        & \textbf{78.72} \\

        \bottomrule
    \end{tabular}
\end{table}

\paragraph{Ablation on Distillation Weight.}
Table~\ref{tab:distill_weight} examines the effect
of the distillation weight $\lambda$ on LIBERO-Plus.
The performance varies non-monotonically with $\lambda$,
indicating that stronger distillation does not
necessarily improve action learning.
While $\lambda=0.1$ performs best on Object and Goal
tasks, $\lambda=0.5$ achieves the highest overall
success rate of 78.72\%, with the best performance
on Long-Horizon tasks.
These results suggest that a moderate distillation
weight provides a favorable balance between
memory-conditioned knowledge transfer and
the original learning objectives.

\begin{table}[htbp]
    \caption{
        Ablation on the distillation weight $\lambda$
        on LIBERO-Plus.
        We evaluate different distillation weights
        for joint video--action self-distillation.
        A moderate weight achieves the best
        overall performance.
    }
    \label{tab:distill_weight}
    \tablestyle{9pt}{1.25}
    \begin{tabular}{lccccc}
        \toprule
        $\lambda$
        & Spatial & Object & Goal & Long & Total \\
        \midrule

        0.1
        & 87.18 & \textbf{87.33}
        & \textbf{74.76} & 65.26 & 78.50 \\

        0.25
        & 84.68 & 83.32
        & 70.24 & 66.85 & 76.13 \\

        \rowcolor[RGB]{230,242,250}
        0.5
        & \textbf{87.18} & 85.70
        & 72.83 & \textbf{69.75}
        & \textbf{78.72} \\

        0.75
        & 82.47 & 84.03
        & 68.58 & 62.45 & 74.25 \\

        1.0
        & 85.85 & 84.03
        & 70.28 & 69.67 & 77.31 \\

        \bottomrule
    \end{tabular}
\end{table}

\paragraph{Inference Efficiency.} Table~\ref{tab:inference_efficiency} compares the
inference latency across three real-world manipulation
tasks.
GoWAM achieves an average latency of 187.6 ms,
slightly higher than $\pi_{0.5}$ (170.5 ms)
but comparable to Fast-WAM (188.8 ms).
Despite incorporating subgoal imagination and
historical memory during training, GoWAM preserves
the inference efficiency of the underlying WAM
architecture by directly predicting actions without
historical memory or video generation.
These results highlight the ability of GoWAM to
improve long-horizon manipulation performance
without sacrificing inference efficiency relative
to its base model.

\begin{table}[htbp]
    \caption{
        Comparison of inference latency (ms) on three
        real-world manipulation tasks.
        GoWAM maintains comparable inference efficiency
        to Fast-WAM without requiring historical memory
        or video generation at inference.
    }
    \label{tab:inference_efficiency}
    \tablestyle{3pt}{1.25}
    \begin{tabular}{lcccc}
        \toprule
        Method
        & Microwave & Stack Plates & Pack Handbag & Average \\
        \midrule

        $\pi_{0.5}$
        & \textbf{169.4} & \textbf{172.1}
        & \textbf{169.9} & \textbf{170.5} \\

        Fast-WAM
        & 193.3 & 190.0 & 183.1 & 188.8 \\

        \rowcolor[RGB]{230,242,250}
        GoWAM
        & 189.6 & 186.1 & 187.2 & 187.6 \\

        \bottomrule
    \end{tabular}
\end{table}


\end{document}